\documentclass[11pt,a4paper]{article}
\usepackage[T1]{fontenc}
\usepackage{lmodern,microtype}
\usepackage[a4paper,inner=25mm,outer=25mm,top=24.5mm,bottom=25.5mm,headheight=14pt,headsep=7mm,footskip=12mm]{geometry}
\usepackage{amsmath,amssymb,amsthm,booktabs,graphicx,xcolor,caption,fancyhdr,titlesec}
\usepackage{tikz}
\usetikzlibrary{arrows.meta}
\definecolor{ink}{HTML}{142F46}
\definecolor{teal}{HTML}{006E6B}
\definecolor{rust}{HTML}{A54623}
\definecolor{subtle}{HTML}{536570}
\usepackage[colorlinks,linkcolor=teal,citecolor=teal,urlcolor=teal,bookmarksnumbered=true]{hyperref}
\hypersetup{pdftitle={Certifying Real Inverse Kinematics for 6R Manipulators},pdfauthor={Joo-Ho Lee},pdfsubject={Joint selection and solution recovery in UFCA-IK}}
\titleformat{\section}{\Large\bfseries\sffamily\color{ink}}{\thesection}{.65em}{}
\titleformat{\subsection}{\large\bfseries\sffamily\color{ink}}{\thesubsection}{.65em}{}
\titlespacing*{\section}{0pt}{2.6ex plus .7ex minus .4ex}{1.1ex}
\titlespacing*{\subsection}{0pt}{2.1ex plus .5ex minus .3ex}{.7ex}
\newcommand{\ii}{\mathrm i}
\newcommand{\CC}{\mathbb C}

\newcommand{\QQ}{\mathbb Q}
\newcommand{\DD}{\mathbb D}
\newcommand{\PP}{\mathbb P}
\newcommand{\OO}{\mathcal O}
\newcommand{\ee}{\varepsilon}
\newcommand{\ad}{\operatorname{adj}}
\newcommand{\diag}{\operatorname{diag}}
\newcommand{\rk}{\operatorname{rank}}

\newcommand{\tr}{^{\mathsf T}}
\newcommand{\ttt}[1]{\par\noindent\textbf{\color{ink}#1}\enspace\ignorespaces}
\newcommand{\CCc}{\CC^\times}
\newcommand{\la}{\lambda}
\newcommand{\Tr}{\operatorname{tr}}
\newcommand{\doi}[1]{\href{https://doi.org/#1}{doi:\nolinkurl{#1}}}
\newtheorem{theorem}{Theorem}
\newtheorem{lemma}[theorem]{Lemma}
\newtheorem{prop}[theorem]{Proposition}
\theoremstyle{definition}

\newcommand{\papertitle}{Certifying Real Inverse Kinematics\\[2pt]for 6R Manipulators}
\begin{document}
\thispagestyle{plain}
\noindent{\sffamily\small\color{teal}\bfseries PREPRINT\hfill\textnormal{December 2026}}\par
\vspace{1pt}\noindent{\color{teal}\rule{\linewidth}{.8pt}}\par\vspace{9pt}
\noindent{\sffamily\bfseries\color{ink}\fontsize{24}{27}\selectfont\papertitle\par}
\vspace{5pt}
\noindent{\sffamily\large\color{teal}Joint selection and solution recovery in UFCA-IK\par}
\vspace{11pt}
\noindent{\large\bfseries Joo-Ho Lee}\par
\noindent College of Information Science and Engineering, Ritsumeikan University, Japan\par
\vspace{8pt}
\begingroup\small\setlength{\leftskip}{1em}\setlength{\rightskip}{1em}
\noindent\textbf{\sffamily\color{ink}Abstract.}\enspace
Eliminating five joints of a six-revolute manipulator can merge several configurations at one angle and introduce roots with no corresponding configuration. We study how to certify the complete list of real solutions using the twelve-column matrix of UFCA-IK. A loop with a single real configuration can admit a complex curve along which every joint varies, forcing rank deficiency for all six choices of retained joints. For a finite, nonempty complex fibre, we relate the existence of a full-rank choice to the linear spans of three-joint displacements. On any given input, at most 150 exact rank evaluations decide whether such a choice exists. Given a witness and rational data, solving the original closure equations over each candidate angle recovers finite fibres with their multiplicities. For regular real solutions, a second procedure establishes completeness when a spectral upper bound equals the number of disjoint contraction boxes. On 1,750 synthetic targets the procedure certified 6,350 real configurations and established infeasibility for 74 targets in the specified model.\par
\endgroup
\vspace{5pt}
\section{Introduction}
Consider a solver that reports zero and a half-turn as candidate values of $q_2$. How many configurations has it found? In the example of Section~\ref{sec:examples}, four regular configurations have $q_2=0$ and none has $q_2=\pi$. Even an exact list of the roots of the elimination determinant leaves the essential question unanswered.

This work is a direct extension of the UFCA-IK framework of Wan and Harada \cite{wan,ware}. We rely on their two arrangements of the closed loop and the twelve-column matrix of their fallback method. Their solver can start the loop at any of six joints, a freedom that lets us ask when the matrix carries enough information to restrict the possible angles to a finite set. Once it does, we still have to account for every configuration above each angle.

\subsection{From elimination to a complete list}
Classical algebraic approaches reduce 6R closure to a univariate polynomial or a matrix eigenvalue problem \cite{raghavan,manocha}. The representation affects both the size and the numerical stability of the elimination \cite{cao}. Kinematic mapping and double quaternions provide alternative coordinates for the displacements \cite{husty,qiao}, while IK-Geo exploits relations among the axes to split the problem into geometric subproblems \cite{ikgeo}.

The difficulty in the opening example arises because projection onto a single joint can merge distinct configurations, and the projected equations can also acquire extraneous roots. We therefore return to the full loop at each candidate angle. If a numerical solver already supplies a list, there is a shorter route. A local test such as $\alpha$-theory \cite{alpha} can distinguish solutions near the candidates. To establish completeness we also need an upper bound that accounts for the rest of the configuration space.

Sections~\ref{sec:rank}--\ref{sec:recovery} follow the elimination route. Section~\ref{sec:cert} derives a count certificate for candidates from any solver. Both the finite rank test and the count certificate can be used without the geometric classification in Appendices A--C.

\section{Choosing the retained joints}\label{sec:rank}
\subsection{Loop closure and the elimination matrix}
For column vectors, let $Z_j=R_z(q_j)$ denote a homogeneous rotation and $F_j$ a fixed proper rigid displacement. Given base $B_0$ and target $T$, write
\begin{equation}\label{eq:fk}
 B_0 Z_1 F_1 Z_2 F_2\cdots Z_6 F_6=T .
\end{equation}
Absorbing $T^{-1}B_0$ into $F_6$ closes the chain, so cyclic shifts preserve the equation. We count real configurations modulo full turns and impose neither joint limits nor collision constraints. The same equation defines a \emph{complex fibre} in $(\CC^\times)^6$, where $z_j=\exp(\ii q_j)$. Equivalently, each joint lies on the complex circle $c_j^2+s_j^2=1$ with $z_j=c_j+\ii s_j$. These coordinates exclude isotropic half-angle pairs but allow singular solutions, even in a finite fibre.

In the local numbering of \cite{wan,ware} the retained triple is $(3,4,5)$, with centre~4. For a displacement $U=(R,p)$ write $n=Re_z$, $h=p\cdot p$ and $g=p\cdot n$. The 14 coordinates
\[
 \rho(U)=(n,p,h,g,p\times n,hn-2gp).
\]
are invariant under a right rotation about $z$. Applying this map to two arrangements of the same loop gives
\begin{align}
 \rho(Z_3 F_3 Z_4 F_4 Z_5 F_5)
 &=\rho(F_2^{-1}Z_2^{-1}F_1^{-1} Z_1^{-1}F_6^{-1}),\label{eq:r1}\\
 \rho(Z_5^{-1} F_4^{-1} Z_4^{-1} F_3^{-1} Z_3^{-1} F_2^{-1})
 &=\rho(F_5 Z_6 F_6 Z_1 F_1).\label{eq:r2}
\end{align}
The invariance removes the final factors $Z_6^{-1}$ and $Z_2$, respectively. To see why the expressions are separately linear in the harmonic vectors $b_j=(1,c_j,s_j)\tr$, observe that left rotations act on the vector blocks and translation by $d$ acts linearly on $(1,\rho)$. For instance, the change in the last block is
\[
 -2d\times(p\times n)+(d\cdot d)n-2gd-2(d\cdot n)d.
\]
The remaining blocks follow by expanding $p+d$ in the definitions of $h$ and $g$.

Each right-hand side has a $14\times9$ coefficient matrix in the products of two harmonic vectors. After moving the constant column to the left, we eliminate the other eight columns with a basis of their full left null space. Taking the full space preserves additional dependencies due to the axis geometry. Stacking the systems and multiplying each equation in turn by $\cos(q_3/2)$ and $\sin(q_3/2)$ gives, by the product-to-sum identities,
\begin{equation}\label{eq:gamma}
 G(q_4)m=0,\qquad G(q)=G_0+G_c\cos q+G_s\sin q,
\end{equation}
where
\[
 m=\big(\cos(q_3/2),\sin(q_3/2),\cos(3q_3/2),\sin(3q_3/2)\big)\tr\otimes b_5 .
\]
A simultaneous sign change of the half-angle coordinates preserves the projective vector, and $m$ is nonzero at every solution. With cyclic labelling restored, write $G_i$ (or $\Gamma$) for the unprojected matrix. We say that centre $i$ \emph{succeeds} if $G_i$ has rank 12 at some angle, called a \emph{witness}. Since the kernel is trivial there, the witness itself cannot be a solution angle.

\subsection{Real and complex solution sets}\label{sec:real}
The meaning of \emph{finite} in the rank question motivated by Conjecture~1 of \cite{wan} depends on the field. The entries of $G_i$ are Laurent polynomials in $z_i$, so infinitely many \emph{complex} values of that joint suffice to force all maximal minors to vanish identically. The next example shows how little the number of real configurations tells us about this obstruction.

\begin{prop}\label{prop:real}
There is a real 6R loop with exactly one real configuration, infinitely many complex configurations and no successful centre.
\end{prop}
\begin{proof}
The construction uses two three-joint blocks with the same twist. In standard Denavit--Hartenberg (DH) notation $F_j=T_z(d_j)T_x(a_j)R_x(\alpha_j)$, both base and target are the identity, and $d_j=0$ throughout. For $c=\cos\alpha=4/5$ and $s=\sin\alpha=3/5$ we have $0<\alpha<\pi/4$. The link data are
\[
 a=(0,0,1,0,0,-1),\qquad
 (\alpha_j)=(\alpha,\alpha,2\alpha,\alpha,\alpha,2\alpha).
\]
Write $U(p,q,r)=R_z(p)R_x(\alpha)R_z(q)R_x(\alpha)R_z(r)$, and denote its values on the two triples by $R$ and $S$. Substituting the orientation equation $R R_x(2\alpha)S R_x(2\alpha)=I$ into the translation leaves $Re_x-e_x$. Closure forces $R$, and hence $S$, to fix $e_x$. What remains is
\[
 R=R_x(t),\quad S=R_x(t'),\qquad t+t'=-4\alpha\pmod {2\pi}.
\]
Over the reals, the last diagonal entry $c^2-s^2\cos q$ of $U$ confines each principal angle to $[-2\alpha,2\alpha]$. Since $4\alpha<\pi$, the required sum is attained only at the common endpoint $t=t'=-2\alpha$. Both middle turns must then vanish, and the third column and row fix the two outer turns of each block at $\pi$. Substitution confirms the configuration $(\pi,0,\pi,\pi,0,\pi)$.

Over $\CC$ the endpoint no longer confines the motion. Let $t$ vary in a short interval just above $-2\alpha$, with $t'=-4\alpha-t$. For either $u=t$ or $u=t'$, the equation $\cos q=(c^2-\cos u)/s^2$ has complex circle solutions with $z_j\ne0$. The third columns of $R_x(\alpha)R_z(q)R_x(\alpha)$ and $R_x(u)$ agree in their axial entry and have the same nonzero transverse squared length $\sin^2u$. A complex rotation about $z$ on the left aligns these columns, after which a right rotation about $z$ aligns the frames.

It remains to check that the motion reaches all six coordinates. Both middle turns already take infinitely many values. For the outer turns, the first entries of the third column and row of $U$ give
\[
 \cos p\sin q+c\sin p(1+\cos q)=0,\qquad
 \cos r\sin q+c\sin r(1+\cos q)=0 .
\]
Fixing either outer turn cuts the middle circle by a nontrivial affine equation, allowing at most two middle values. Each outer turn must therefore vary over an infinite set as well. For every $i$, the maximal minors of $z_iG_i$ are polynomials with infinitely many zeros, so they vanish identically.
\end{proof}

The finite test below gives the six generic ranks $(8,10,8,8,10,8)$. Although the unique real solution is singular, the arm can have full mobility elsewhere. Cutting immediately before joint~2 preserves the ranks up to cyclic relabelling and gives geometric Jacobian determinant $1188/15625$ at $(0,0,0,\pi/2,0,0)$ in the new order, with angular rows first.

\subsection{The rank condition for a finite complex fibre}\label{sec:geometric}
\ttt{Rank assertion for the full matrix.} If a real loop has a finite, nonempty complex torus fibre, at least one of its six matrices in \eqref{eq:gamma} attains column rank~12. Here rank is measured before row selection. The implementation in \cite{ware} also has other solution paths.

The difficulty lies in passing from joint angles to a projective space of displacements. An intersection there may persist as the test angle varies even when its points have no joint parametrization. The argument in Appendices A--C examines where such intersections can occur. Its organizing quantity is $r_i$, the dimension of the linear span of the dual-quaternion displacements of the triple centred at $i$, including the closing link when appropriate. Isolated closure excludes coincident neighbours, leaving the dimensions $4,6,8$ of local coupling theory \cite{bonds,bonds2,bennett}.

Three consecutive eights already suffice (Proposition~A.1). For instance, if the first four open links have nonzero twist sines and $d_2d_3d_4\ne0$, one can choose $(5,6,1)$ before the target is known, subject to the fibre hypothesis. For dimensions six and eight, Proposition~B.1 uses the cyclic order to rule out simultaneous obstructions. Proposition~C.1 handles a concurrent or parallel triple. The nonemptiness assumption matters here, as the empty fibre in Appendix~C.10 illustrates.

\section{Deterministic selection of a retained triple}\label{sec:selection}
For a particular target we can decide the rank question directly, without classifying its fibre. In projective half-angle coordinates $[u:v]$ the test angle has cosine and sine $(u^2-v^2,2uv)/(u^2+v^2)$. Clearing the denominator gives
\[
 H_i(u,v)=(u^2+v^2)G_0+(u^2-v^2)G_c+2uvG_s
\]
in the local ordering for centre $i$. This binary quadratic matrix includes the half-turn at $[0:1]$.

\begin{theorem}[Finite decision]\label{thm:select}
At distinct real projective test points let the observed exact ranks of $H_i$ be $r^{(1)},\ldots,r^{(n)}$. If
\begin{equation}\label{eq:deficit}
 \sum_{j=1}^{n}\max(0,s-r^{(j)})>2s ,
\end{equation}
then the generic rank is less than $s$. In particular a successful centre can be found, or its absence certified for all six choices, in at most 150 exact rank evaluations.
\end{theorem}
\begin{proof}
Consider a single $s$-minor as a binary form of degree $2s$. At a point of rank $r<s$, constant invertible row operations on its submatrix make at least $s-r$ rows zero at that point. By multilinearity, the minor has a zero of order at least $s-r$, also in the chart at infinity. The sum in \eqref{eq:deficit} exceeds the degree, forcing the minor to vanish identically. For $s=12$ even a deficit of one at each trial suffices after 25 points, giving the bound of $6\cdot25$ evaluations.
\end{proof}

The exact implementation visits the centres in order $(4,3,2,5,1,6)$ at each trial, dropping a centre when \eqref{eq:deficit} applies. The schedule starts at $[2:1]$, hence $(c,s)=(3/5,4/5)$. Any 25 distinct real rational pairs in projective space suffice. Pivot rows of a successful evaluation give a constant selector $S$ with
\[
 K(q)=(SG(\delta))^{-1}SG(q),\qquad K(\delta)=I_{12}.
\]
Here $\delta$ denotes the witness. Projection preserves every vector in the original kernel but can introduce new ones, which is why candidate angles require a closure check. If the test exhausts all six centres, it certifies rank deficiency of those six pencils.

\ttt{Numerical selection.} For numerical candidate generation, an SVD of $[G_0,\ G_c/\sqrt2,\ G_s/\sqrt2]$ supplies an orthonormal row basis $W$. We score each trial by the smallest singular value of
\[
 \tfrac{1}{\sqrt{3}} W\big((1,\sqrt2\cos\delta,\sqrt2\sin\delta)\tr\otimes I_{12}\big).
\]
The implementation screens trials at a relative SVD threshold of $10^{-10}$ and a minimum score of $10^{-7}$, then constructs a fixed left inverse by thin QR factorization at the selected trial. A small numerical score guides the search. Certifying an identity of minors requires the exact test above.

\section{Exact recovery above a hidden angle}\label{sec:recovery}
A witness lets us choose a rational chart whose omitted angle is known to be free of solutions. For rational fixed transformations and a witness from Section~\ref{sec:selection} with rational sine and cosine, write $a=\cos\delta$, $b=\sin\delta$ and $t=\cot((q_4-\delta)/2)$ in the local order of Section~\ref{sec:rank}. The inverse change of coordinates is
\[
 c_4=\frac{a(t^2-1)-2bt}{1+t^2},\qquad
 s_4=\frac{b(t^2-1)+2at}{1+t^2}.
\]
Since the kernel at $\delta$ is zero, $P(t)=(1+t^2)SG(q_4)$ has an invertible leading coefficient and its determinant, normalized to a monic polynomial $D$, has degree 24. In factoring $D$ over $\QQ$ we remove the poles $t^2+1$ and keep every other factor, including those without real roots, for complex recovery.

\subsection{Closure over a factor}
For an irreducible factor $f$ of exponent $e$, define
\[
 A=(F_1Z_2F_2Z_3F_3)^{-1},\qquad C=Z_4F_4Z_5F_5Z_6F_6.
\]
Closure requires $A=CZ_1$. Since $1+t^2$ is invertible modulo $f^k$, the rational expressions for joint~4 make sense in this quotient. Eliminating the remaining turn $Z_1$ gives the slice
\begin{equation}\label{eq:slice}
 n(A)=n(C),\quad p(A)=p(C),\quad
 c_i^2+s_i^2=1\ (i=2,3,5,6),\quad f(t)^k=0.
\end{equation}
To recover the eliminated turn, observe that $A^{-1}C$ fixes $e_z$ and has zero translation. Its planar block is orthogonal with determinant one, hence the planar part of $R_z(-q_1)$. Entries $(1,1)$ and $(1,2)$ give $c_1,s_1$ uniquely. The argument uses polynomial identities valid over commutative quotient rings, a point that matters when $k>1$. Equality of all 14 coordinates of $\rho$ generates the same ideal because the last eight are polynomials in the first six.

\begin{theorem}[Recovery from a regular projection]\label{thm:recover}
Given an exact witness, the slices at $k=1$ recover the distinct complex configurations. For a finite fibre, the slices at $k=e$ recover their local algebra lengths. A unit slice contains no configuration. A positive-dimensional slice detects a positive-dimensional complex fibre.
\end{theorem}
\begin{proof}
\emph{Distinct points.} We first show that the determinant vanishes in the local closure ring. At any solution at least one of the pairs $(u,v)=(1+c_3,s_3)$ and $(s_3,1-c_3)$ has a unit component, giving a local representative of the projective vector in \eqref{eq:gamma}. The four harmonic entries are proportional to
\[
 (u,v,uc_3-vs_3,vc_3+us_3).
\]
Since the row identities hold modulo the loop and circle equations, multiplication by the adjugate of $P$ gives $Dm=0$. A unit component of $m$ forces $D=0$, so the point belongs to exactly one nonpole factor. Conversely, restoring joint~1 in \eqref{eq:slice} recovers the loop. This correspondence covers positive-dimensional components as well as isolated points.

\emph{Multiplicity.} All other factors are units in the local ring, whence $f^e=0$ already holds there. Imposing it leaves the local length unchanged. One can often stop earlier. If the dimensions of $R/f^kR$ and $R/f^{k+1}R$ agree in the finite algebra $R$, then $f^kR=f^{k+1}R$, and iterating to $e$ gives $f^kR=0$.
\end{proof}

For a finite slice we use standard monomials and multiplication matrices in the spirit of rational univariate representation \cite{rur}. Write $M_g$ for multiplication by $g$. The identity $\Tr M_g=\sum_P\mu_Pg(P)$ follows by restricting to the local algebras of lengths $\mu_P$. The trace pairing has rank $r$, the number of distinct points, since evaluation on the reduced quotient is surjective. Choose a linear form $\ell$ whose multiplication characteristic polynomial has square-free part of degree $r$. Testing weights $(1,j,\ldots,j^8)$ on the nine variables requires at most $8\binom{r}{2}+1$ distinct integers, because any pair of points excludes at most eight.

For each coordinate $x$, solve for the coefficients of $p_x$ of degree below $r$ using
\[
 \sum_{b=0}^{r-1}\Tr(M_\ell^{a+b})[z^b]p_x=\Tr(M_\ell^a M_x),
 \qquad 0\le a<r .
\]
The matrix of this system factors into a Vandermonde matrix, $\diag(\mu_P)$ and the transposed Vandermonde matrix, yielding $p_x(\ell(P))=x(P)$. Separation and conjugation identify real points with real roots of the separating polynomial. Before square-free reduction its exponents give the local lengths. The next two examples show why one cannot read these data from the projected determinant.

\subsection{Two exact controls}\label{sec:examples}
\ttt{Four simple points above one angle.} We return to the mechanism of Section~4.4 in \cite{wan}. The base and target are the identity, with
\[
 a=(1,1,0,0,2,1),\qquad d=0,\qquad
 \alpha=\tfrac{\pi}{2}(1,1,1,1,1,0).
\]
The maximal ranks $(12,12,12,10,12,12)$ leave five choices. Although the exact schedule selects centre~3, centre~2 exposes the shared angle from the introduction. At $[2:1]$, pivot rows 1--6 and 13--18 in the supplied basis give
\[
 D(t)\ \propto\ (t+2)^4(2t-1)^{16}(73t^2-28t+52)^2 .
\]
Over the three factor fields the full matrix has ranks $8,6,10$, respectively. Solving the slices eliminates the last two factors even over $\CC$. The first, $t=-2$, corresponds to $q_2=0$ and admits four simple solutions. Writing $u=-1/4$ and choosing $v=\pm\sqrt{15}/4$ and $\epsilon=\pm1$ independently gives
\begin{align*}
 (c_1,s_1)=(c_6,s_6)&=(u,v), & (c_2,s_2)&=(1,0),\\
 (c_3,s_3)&=\epsilon(2uv,v^2-u^2), &
 (c_4,s_4)&=(0,\epsilon),\quad(c_5,s_5)=(0,-\epsilon).
\end{align*}
The half-turn has the largest kernel and no completion. At zero, selecting a single null vector would miss the distinction between the four completions.

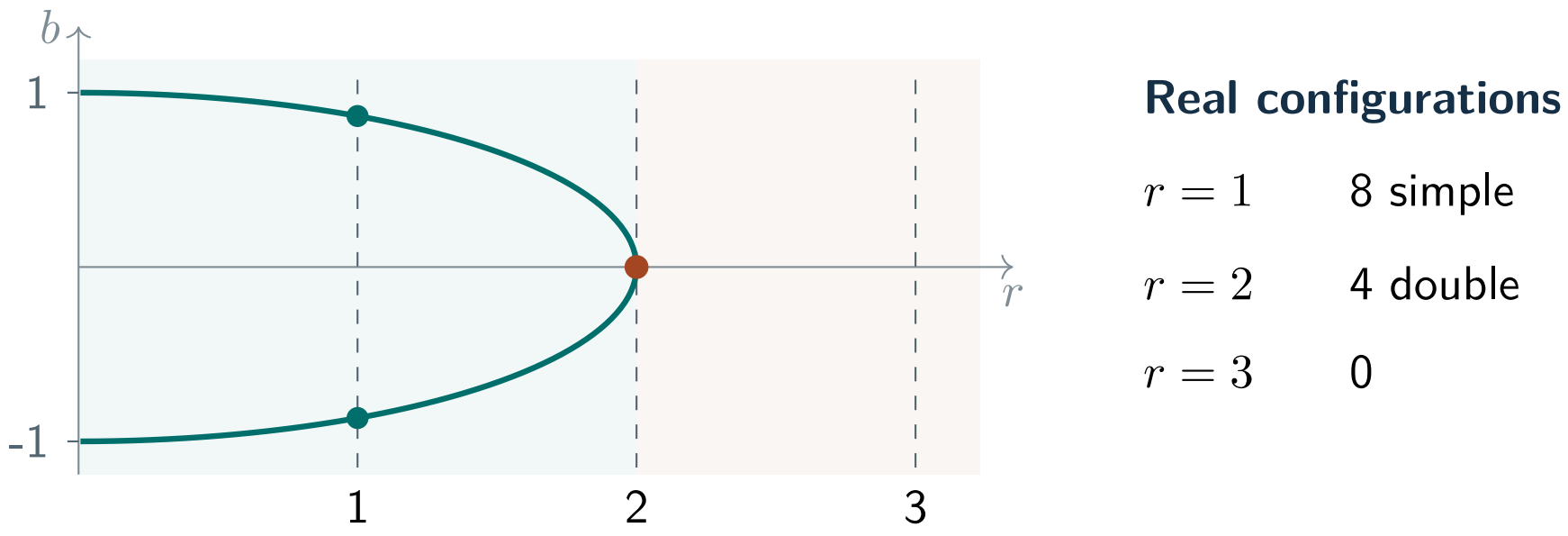
\begin{figure}[htbp]
\centering
\begin{tikzpicture}[x=2.05cm,y=1.28cm,font=\sffamily\small]
 \fill[teal!5] (0,-1.19) rectangle (2,1.19);
 \fill[rust!5] (2,-1.19) rectangle (3.23,1.19);
 \draw[subtle!75,->] (0,-1.19)--(0,1.38)node[left]{$b$};
 \draw[subtle!75,->] (0,0)--(3.35,0)node[below]{$r$};
 \foreach \a in {1,2,3}{\draw[subtle,dashed,thin](\a,-1.15)--(\a,1.15);\node[below]at(\a,-1.18){\a};}
 \foreach \v in {-1,1}{\draw[subtle](0,\v)--(-.04,\v)node[left]{\v};}
 \draw[teal,very thick,domain=-89.8:89.8,samples=100] plot ({2*cos(\x)},{sin(\x)});
 \foreach \v in {-.8660254,.8660254}{\fill[teal](1,\v)circle(2.3pt);}
 \fill[rust](2,0)circle(2.5pt);
 \node[anchor=west,text=ink] at (3.75,.95){\bfseries Real configurations};
 \node[anchor=west]at(3.75,.42){$r=1$\qquad 8 simple};
 \node[anchor=west]at(3.75,-.09){$r=2$\qquad 4 double};
 \node[anchor=west]at(3.75,-.6){$r=3$\qquad 0};
\end{tikzpicture}
\caption{The real branches $b=\pm\sqrt{1-r^2/4}$ for positive $r$. Each plotted point represents four independent sign choices. The projected determinant is identical at the three marked abscissae.}\label{fig:branch}
\end{figure}

\ttt{One determinant, three real counts.} Now fix $a=(0,1,1,0,0,0)$, $d=0$ and $\alpha=\tfrac{\pi}{2}(1,0,1,1,1,0)$ and vary only the distance $r$ to the target. With identity base, rotation $R_y(\pi/2)$ and position $(r,0,0)\tr$, centre~4 at the same witness gives the following monic determinant for all three distances $r=1,2,3$ (rows $1$--$8$, $10$, $23$, $24$ and $26$).
\[
 D(t)=\frac{(t-3)(3t+1)(t+2)^3(2t-1)^3(t^2+1)^8}{24}.
\]
The full matrix rejects the first two roots. For the remaining nonpole factors, position reduces to the sum of two planar unit vectors with second coordinates $b,-b$. For $r>0$, setting $h,e=\pm1$ independently yields
\begin{align*}
 b^2&=1-r^2/4, &(c_1,s_1)&=(h,0), &(c_2,s_2)&=(hr/2,b),\\
 (c_3,s_3)&=(r^2/2-1,-hrb), &(c_4,s_4)&=(e,0), &(c_5,s_5)&=(hb,er/2),\\
 (c_6,s_6)&=(he,0).
\end{align*}
The third column $(r/2,0,-hb)\tr$ and third row $(hr/2,0,-hb)$ of the relative wrist rotation determine the wrist pairs. The dependence on $r$ is now explicit. At $r=1$ the two branches in Figure~\ref{fig:branch} yield eight real configurations. They meet at $r=2$, leaving four double points of total length eight, and at $r=3$ neither branch is real.

\section{An exhaustive real-solution certificate}\label{sec:cert}
The exact slices resolve even the double points in Figure~\ref{fig:branch}. For a list of regular real configurations, however, we can often avoid constructing a rational quotient algebra from long floating-point inputs. We seek $L\le n_{\rm real}\le U$ by counting twice. A projection gives the upper bound $U$, while disjoint neighbourhoods in the original loop give the lower bound $L$. When the counts agree, no matching of projected roots to configurations is necessary. This procedure needs no rank witness from Section~\ref{sec:selection}.

\subsection{The rigid model represented by the input}
In the pose equation $B_0 Z_1 F_1\cdots Z_6 F_6=T$, each floating-point entry represents an exact dyadic rational. For a rotation block $R$ let $d=(R_{32}-R_{23},R_{13}-R_{31},R_{21}-R_{12})^\mathsf T$. We take $p$ to be the column associated with the largest diagonal entry of
\[
 \begin{bmatrix}1+\Tr R&d^\mathsf T\\d&R+R^\mathsf T+(1-\Tr R)I\end{bmatrix}
\]
with ties resolved by the first index. The column defines a quaternion up to real scale. Keeping the input translation $s$ gives the dual quaternion $(p,(0,s)p/2)$. For an exact rotation the matrix above is four times the unit quaternion outer product, so the rotation is preserved. For rounded entries this convention selects a nominal rigid transform. After folding $T^{-1}B_0$ into $F_6$, we represent each $Z_i$ by $u_i+v_i\mathbf{k}$ with $[u_i:v_i]$ real and projective, allowing a half-turn.

Near a workspace boundary this choice has observable consequences. Rounding a pose obtained by forward kinematics and normalizing its rotation can move it outside the reachable set. The certificate applies to the resulting nominal arm and target.

\subsection{A projected upper bound}
Split a cyclic ordering of the loop into two triples. Here $m$ denotes the eight entries of $(u_1,v_1)\tr\otimes(u_2,v_2)\tr\otimes(u_3,v_3)\tr$, and $m'$ denotes the corresponding tensor for the second triple. By multilinearity the first displacement is $Xm$ and the quaternion conjugate of the second is $Ym'$. Conjugation gives the inverse up to real scale, so real closure requires $[Xm]=[Ym']$. Whenever $Y$ passes the invertibility test, $M=Y^{-1}X$ determines $m'$ projectively from $m$.

The tensor structure supplies the equations we need. Among the 36 unordered pairwise products of entries of $m'$, only 27 monomials occur because equal sums of the three binary indices give equal products. Substituting $Mm$ in the nine differences yields necessary equations, of which we retain eight independent rows modulo $1\,000\,003$ after clearing denominators. If that selection fails we try another projection. With one first-triple pair written as $[1:t]$ and the others as $[u:v],[a:b]$, multiplying each equation by each of $ua,ub,va,vb$ gives 32 equations
\[
 (A+tD+t^2 C)w=0,\qquad
 w=(u^3,u^2v,uv^2,v^3)^\mathsf T\otimes(a^3,a^2b,ab^2,b^3)^\mathsf T.
\]

\begin{lemma}[Projected count]\label{lem:count} Assume the $8\times8$ map $Y$ is invertible. Suppose $N=[D\ C]$ is invertible and every real eigenvalue of the top 16 rows $P$ of $-N^{-1}A$ is simple. Then the number of distinct real solutions is at most the number of real roots of $\det(tI-P)$.

\end{lemma}
\begin{proof} At $[0:1]$ the homogeneous equation would require $Cw=0$, impossible because $C$ has full column rank. Everywhere else $-N^{-1}Aw=\binom{tw}{t^2w}$, whose first block reads $Pw=tw$. The key is simplicity. It fixes the line of $w$, which determines both real projective pairs because the cubic embedding is injective and the factors of a nonzero pure tensor are unique up to scale. With $t$ known this fixes $m$, hence $m'$ and all six angles. An extraneous eigenvalue only enlarges the bound. \end{proof}

The two examples of Section~\ref{sec:examples} suggest what can go wrong in a projection. A real eigenvector may fail to factor into two cubic monomial vectors, or its implied second triple may violate the tensor relations. Either defect can make the bound loose. Two true configurations sharing the projected angle preclude simplicity altogether. In such cases we can shift the split cyclically, project a different joint or change the real chart by
\[
 [u:v]=[h u'-jv':j u'+hv'],\qquad h^2+j^2>0 .
\]
One successful projection suffices. If none passes, the construction supplies no upper bound.

\subsection{Rigorous arithmetic for the spectrum}
To count real eigenvalues rigorously we enclose the characteristic coefficients using integer arithmetic with directed rounding. Here the norm is the maximum row sum, $S=2^b$, and the letters $L,U$ denote local matrix variables. Scaling $N,-A$ by a common power of two gives $J_0,L_0$, whose entrywise floors $J,L$ have errors below one per entry. In this subsection $Y,X$ denote integer approximations to $S^2J_0^{-1}$ and $S J_0^{-1}L_0$ obtained by dyadic elimination.

The residuals, including the allowance for flooring, are bounded by
\[
\begin{split}
 E &= \|S^2 I-YJ\|+32\|Y\|,\\
 D_* &= \|SL-JX\|+16S+32\|X\|.
\end{split}
\]
If $E<S^2$, a geometric series for $(YJ_0)^{-1}$ proves invertibility and gives
\[
 \|S J_0^{-1}L_0-X\|\le \|Y\|D_*/(S^2-E).
\]
The numerator comes from bounding $SL_0-J_0X$ and multiplying by the inverse estimate. With $\epsilon$ the upward rounding of the right-hand side, the top 16 rows $U$ of $X$ approximate $SP$ to norm error at most $\epsilon$.

Starting from $B_0=I$, the exact characteristic coefficients satisfy
\[
 c_j=-\Tr(PB_{j-1})/j,\qquad B_j=PB_{j-1}+c_jI,\quad j=1,\dots,16 .
\]
These identities follow by comparing coefficients of $(tI-P)\operatorname{adj}(tI-P)=\det(tI-P)I$ and using the trace of the adjugate as the derivative of the determinant. With $V$ approximating $SB_{j-1}$ to norm error $e$, set $Z=\lfloor UV/S\rfloor$. Its error is bounded by
\[
 z=\left\lceil(\|U\| e+\epsilon(\|V\|+e))/S\right\rceil+16.
\]
Starting at $V=SI$ with $e=0$, we allow an error $\lceil16z/j\rceil+1$ in $\lfloor-\Tr Z/j\rfloor$ and add it to $z$ for the next matrix step.

\ttt{Real-root isolation.} The four substitutions $t=\pm x,\pm1/x$ reduce the count to $0<x<1$ after clearing powers of $x$. We check nonvanishing at every chart endpoint and subdivision point. On a dyadic interval $(l,r)$, the map $x=(l+ru)/(1+u)$ takes $u>0$ onto the interval. Once the denominator is cleared and every coefficient sign is certified, Descartes' rule excludes roots for zero sign variations and gives one simple root for a single variation. More variations call for bisection. An inconclusive sign test requires higher precision or another chart.

For each accepted interval $(l/2^d,(l+1)/2^d)$ the record stores the sign, a reciprocal flag, $l$ and $d$. The checker reconstructs the entire subdivision. Rechecking the excluded intervals is essential, because the isolators alone would establish only a lower bound.

\subsection{Disjoint lower bounds in the original loop}
An isolator gives a starting angle. Approximate adjugate columns supply $w$, from which ratios of adjacent monomials suggest the other projective pairs. We can tolerate error at this stage because the subsequent test works directly in six joint coordinates, independently of the eigenvector.

\ttt{Local coordinates.} Six integer pairs $(a_i,b_i)$ specify the centre of a box. Replacing $D_i=(a_i+b_i\mathbf{k})F_i$ in the folded loop by $(1+x_i\mathbf{k})D_i$ changes the joint angle by $2\arctan x_i$. Let $f(x)$ collect the six primal and dual vector coordinates of the resulting product. The primal quaternion has nonzero norm for real pairs, so when both vectors vanish, primal--dual orthogonality also forces the dual scalar to vanish. It follows that $f=0$ is equivalent to closure.

Dividing $f$ by $\prod_i\|D_i\|_1$ bounds every monomial coefficient in magnitude by one, by submultiplicativity of the component sum. Multilinearity makes the pure second derivatives zero and bounds each mixed derivative by $(1+r)^4$ on a cube of radius $r\le1$. For a rational approximation $W$ to the inverse of $f'(0)$, write
\[
 \beta=\|Wf(0)\|_\infty,\quad \eta=\|I-Wf'(0)\|_\infty,\quad H=480\|W\|_\infty .
\]
The last constant bounds $6\cdot5(1+r)^4\|W\|_\infty$. Check by integer arithmetic
\[
 \beta+\eta r+Hr^2/2<r,\qquad \eta+Hr<1,\qquad r=2^{-80}.
\]
Under these inequalities $x\mapsto x-Wf(x)$ maps the cube into itself and is contractive. Its unique fixed point is the unique zero of $f$ in the cube because $\eta<1$ forces $W$ to be invertible.

\ttt{Separation.} For every pair of centres there must be a joint with
\[
 |ad-bc|>2r\sqrt{(a^2+b^2)(c^2+d^2)} .
\]
After normalization the left-hand side is the absolute sine of the half-angle difference, so we can square the test and work entirely with integers. If two boxes shared a point, their half-angle distance modulo $\pi$ would be at most $2\arctan r$ in every joint, contradicting the inequality.

\begin{theorem}[Equality certificate]\label{thm:count}
Assume the real rigid model above. Suppose an invertible $Y$ for the split and an invertible $N$ have been established, the real spectrum in Lemma~\ref{lem:count} has been exhaustively isolated with simple roots, and $L$ mutually separated contraction boxes have passed the tests above. If $L=U$, these boxes contain every real configuration, each exactly once. If $U=0$, the real fibre is empty.
\end{theorem}
\begin{proof}
Each contraction supplies one configuration, and separation makes these $L$ configurations distinct. Lemma~\ref{lem:count} allows at most $U$ configurations anywhere in the real fibre. At equality there is no room for an additional solution, regardless of how the candidate boxes were obtained.
\end{proof}

\subsection{Search order and stopping criteria}
The implementation separates the numerical search from the decision to accept a list.
\begin{enumerate}
\setlength{\itemsep}{2pt}
\item After polishing the numerical candidates of Section~\ref{sec:selection} against the loop, the solver keeps candidates with scaled pose errors below $10^{-11}$ and groups wrapped joint vectors within $10^{-6}$ radians in the maximum norm. It initiates global reconstruction if the minimum scaled Jacobian singular value is below $10^{-6}$, a local test fails or the search returns no candidate.
\item A request for completeness always triggers the upper-bound calculation. The solver visits cyclic starts $(1,3,5,2,4,6)$, initially projecting the middle joint of the first triple. It tries the original chart followed by $(h,j)=(3,1)$, allowing the last and first joints as alternatives in the shifted chart. Precision ranges from 384 to 2,304 fractional bits.
\item Equality of the bounds accepts the boxes. For $L<U$, all real isolators supply a new list to be certified and separated. If the gap persists the search continues within the chart and precision budget. A contradictory $L>U$ signals a verification error.
\item The count proof returns \texttt{complete} or \texttt{empty}. Exhausting the schedule leaves the case \texttt{unresolved}. In adaptive mode a regular local pass may stop at \texttt{local\_only}, which reports a lower bound.
\end{enumerate}
The final proof record includes a digest of the input, the split, projection, chart, precision, isolators and integer half-angle centres. Validation reconstructs the matrices and checks the inequalities without rerunning numerical root search. Multiple real roots generally prevent the contraction or simple-spectrum test. The rational procedure of Section~\ref{sec:recovery} provides a separate route for exact data.

\section{Experiments}\label{sec:experiments}
\subsection{Inputs and controls}
We evaluated our implementation on 1,750 synthetic arm--target pairs, 350 per nominal geometry family. Reusing arms with different targets gives 1,300 distinct fixed-link arrays. The first 1,450 records served for development and diagnosis. A second panel of 300 records uses disjoint arm indices. All comparisons below are internal to our implementation.

For joint $i=1,\ldots,6$ and arm index $j$, the integer $h=(j+1)i$ determines the baseline geometry and the ordinary forward kinematics (FK) input through
\begin{align*}
 a_i&=0.36\cos(1.89h)+0.12,& d_i&=0.22\sin(0.55h),\\
 \alpha_i&=1.15\cos(1.045h)+0.55,&
 q_i&=\pi\sin(0.358h+0.11i^2).
\end{align*}
The base rotates by 0.9 rad about $z$ and translates by $(0.15,-0.4,0.7)\tr$. The wrist family sets $a_4=a_5=d_5=0$ and $(\alpha_4,\alpha_5)=(\pi/2,-\pi/2)$. The parallel and near-parallel families use $(a_2,a_3)=(-0.37,-0.29)$ and twists $(0,0)$ or $(10^{-6},-10^{-6})$. The equal-ratio family sets $d_i=0$, $a_i=0.3\sin\alpha_i$. These descriptions apply before rounding.

The first panel combines 1,000 ordinary FK targets with 450 stress targets. The latter bring $q_5$ toward zero for wrists, $q_3$ toward zero for the two parallel families and all angles toward zero otherwise. Perturbations range in magnitude from $10^{-10}$ to $10^{-2}$ rad. The additional panel uses indices 500--799 with 20 ordinary, 30 stress and 10 translated targets per family. Its stress scales range from $1.2\times10^{-11}$ to $1.7\times10^{-3}$ rad. For translated targets the displacement is $\lambda(\cos j,\sin j,\cos(1.7j))\tr$ for $\lambda=0.14$ or $5$. The frozen binary arrays define the actual tests.

\begin{table}[!ht]
\caption{Selected exact controls, separate from the 1,750 binary64 inputs. Each rank is the maximum for its centre. A dash marks a failed search over all six centres. The last column counts distinct real configurations.}\label{tab:rank}
\centering\small
\begin{tabular*}{\linewidth}{@{\extracolsep{\fill}}lrrrrrrrr@{}}
\toprule
Control & $G_1$ & $G_2$ & $G_3$ & $G_4$ & $G_5$ & $G_6$ & Selected & Real\\\midrule
Shared angle (Section~\ref{sec:examples}) &12&12&12&10&12&12&3&4\\
Spherical C (Appendix C.10)&10&11&12&10&10&12&3&4\\
Parallel P (Appendix C.10)&12&11&12&12&10&12&4&4\\
One real (Proposition~\ref{prop:real})&8&10&8&8&10&8&--&1\\
Empty complex (Appendix C.10)&8&10&8&10&8&10&--&0\\
\bottomrule
\end{tabular*}
\end{table}
\clearpage
\begin{table}[!ht]
\caption{Certified counts for the normalized model. The last two columns divide nonempty cases according to whether the initial list passed verification or required reconstruction.}\label{tab:panel}
\centering\small
\begin{tabular*}{\linewidth}{@{\extracolsep{\fill}}lrrrrr@{}}
\toprule
Group & Targets & Real roots & Empty & List verified & Rebuilt\\
\midrule
Initial stress &100&330&8&32&60\\
Development stress &200&736&14&79&107\\
Validation stress &150&518&9&54&87\\
Ordinary FK &1,000&3,810&0&997&3\\
\midrule
Additional FK &100&356&0&100&0\\
Additional stress &150&550&8&44&98\\
Translated targets &50&50&35&15&0\\
\midrule
\textbf{Total}&\textbf{1,750}&\textbf{6,350}&\textbf{74}&\textbf{1,321}&\textbf{355}\\
\bottomrule
\end{tabular*}
\end{table}

\subsection{Certified counts and recovery of closely spaced solutions}
The bounds agreed on all 1,750 inputs (Table~\ref{tab:panel}). Of the 6,350 certified configurations, 5,044 came from 1,321 initial lists that passed verification and 1,306 from 355 reconstructed lists. The largest list contained 14 configurations. Successful certificates used between 384 and 1,728 fractional bits.

A zero upper bound established emptiness for 74 targets. While 35 of these were translated targets, the other 39 came from FK stress tests. The latter result may seem surprising. In these tests the input and target rotations were rounded and normalized separately, so the generating angles need no longer solve the equations being certified.

\begin{table}[!ht]
\caption{Results by nominal geometry. The last two columns refer to our earlier local procedure on the first 290 records per family. The complete calculation covers all 350 records per family.}\label{tab:family}
\centering\small
\begin{tabular*}{\linewidth}{@{\extracolsep{\fill}}lrrrrr@{}}
\toprule
Family & Real roots & Empty & Rebuilt & Affected targets & Missing roots\\
\midrule
Skew &1,348&11&61&17&17\\
Spherical wrist &1,632&9&70&0&0\\
Parallel &1,250&13&70&17&17\\
Near-parallel &1,266&7&72&8&8\\
Equal ratios &854&34&82&11&17\\
\midrule
Total &6,350&74&355&53&59\\
\bottomrule
\end{tabular*}
\end{table}

On input~3 of the first panel, two solutions have $q_2$ near $3.76\times10^{-9}$ and $3.42\times10^{-8}$ rad. Even the largest of their six angular differences is below $10^{-6}$ rad. A proximity rule can merge the pair, whereas a count deficit forces the solver to look again.

The effect is visible in our earlier local procedure. Its 6,021 valid boxes on the first panel covered only 5,335 of 5,394 distinct configurations because several boxes could enclose the same root. The 59 missed configurations were concentrated in 53 targets, for which the count rose from 147 to 206 after recovery (Table~\ref{tab:family}).

The current adaptive procedure matched the final lists even on the 1,321 targets where it stopped with a local proof. To test how it would respond to an omission, we removed one of the six regular proposals on record~0 of the first panel. All five remaining roots passed local certification. Requiring the global count exposed the deficit and recovered the sixth solution. The tables exclude this deliberately modified case.

\subsection{Checks on the counts and the elimination equations}

We replayed every final certificate. On the 300 additional inputs we also compared projections of joints 2 or 4 against projections of joints 3 or 6 in an earlier implementation. These runs shared algebraic routines and a computing environment. The lists agreed under a unique one-to-one matching with the absolute sine of each half-angle difference below $2^{-78}$. A Cartesian FK contraction check succeeded on all 956 configurations in this panel.

The rational controls also exercise singular solutions. Among 37 distinct real points in nine finite cases, four of the five singular points occur at $r=2$ in Figure~\ref{fig:branch}. The fifth belongs to a control with seven real points. Two further controls cover a positive-dimensional complex slice and the absence of a witness in Proposition~\ref{prop:real}. Table~\ref{tab:rank} gives representative rank profiles.

For the four cases of Section~\ref{sec:examples} we bypassed the projected determinant by solving the six circle equations and the direct $3+3$ Cartesian matrix equality in twelve variables. In the same computer algebra library, a Gr\"obner basis and the signature of the multiplication-trace form reproduced the real counts $(4,8,4,0)$ and complex lengths $(4,8,8,8)$. After quotienting out the radical of the trace form, a real point contributes one positive square, while the two squares of a conjugate pair have opposite signs and cancel in the signature.

To test the coordinate change used in the appendices, we compared row spaces at $(c,s)=(3/5,4/5)$ on ten loops in all six cyclic orders. The displacement equations and spin-coordinate quadrics agreed in all 60 comparisons, spanning all nine ordered pairs of coupling dimensions. Of the resulting ranks, 35 were full and 25 deficient.

\subsection{Cost of generating local candidates}
Does an initial numerical search save time when a complete list is required? On the 300 additional inputs we compared two paths. The hybrid path checks the initial list from the retained-joint search against the count, while the direct path begins with global reconstruction. Both use the same normalized model and verification routines. An overlapping 60-input pilot is excluded from the timings.

A single Python 3.12.16 process ran on one logical CPU of a shared AMD EPYC 9V74 host, with BLAS and OpenMP thread counts set to one. We warmed both paths on one input per family, alternated which path ran first, and reversed input and path order on a second pass. We timed whole solve calls with a monotonic nanosecond clock. Each per-input time is the mean of two calls. Table~\ref{tab:time} reports medians of those means and, separately, medians of paired ratios.

\begin{table}[htbp]
\caption{Paired runtimes of our implementation in milliseconds. $H$ denotes hybrid and $D$ direct global recovery. Both returned complete, matching lists in all 600 comparisons.}\label{tab:time}
\centering\small
\begin{tabular*}{\linewidth}{@{\extracolsep{\fill}}lrrrrr@{}}
\toprule
Group & Inputs & $H$ (ms) & $D$ (ms) & $H/D$ & $H<D$\\\midrule
Additional FK &100&157.3&142.8&1.109&27\\
Additional stress &150&209.8&172.2&1.190&30\\
Translated &50&124.9&98.0&1.231&7\\\midrule
All &300&167.0&146.3&1.151&64\\\bottomrule
\end{tabular*}
\end{table}

\begin{figure}[!ht]
\centering
\begin{tikzpicture}[x=5.5cm,y=3.35cm,font=\small\sffamily]
 \fill[teal!5] (.5,0) rectangle (1,1);
 \foreach \i/\j in {0/0,.25/25,.5/50,.75/75,1/100}{
  \draw[subtle!23] (.5,\i)--(2.8,\i);
  \node[left,subtle]at(.5,\i){\j\%};}
 \foreach \v in {0.5,1.0,1.5,2.0,2.5}{\node[below,subtle]at(\v,0){\v};}
 \draw[subtle] (.5,1)--(.5,0)--(2.8,0);
 \draw[rust,dashed](1,0)--(1,1.03);
 \input{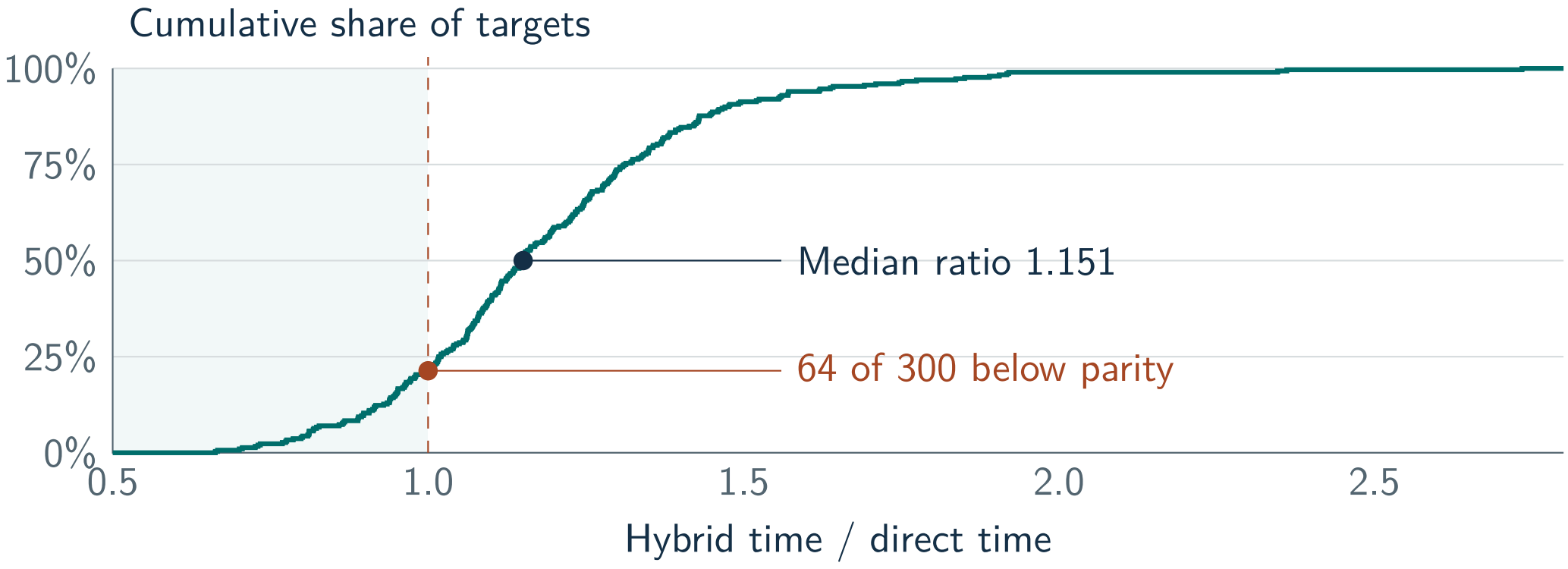}
 \fill[rust] (1,.21333)circle (2.4pt);
 \fill[ink] (1.15068,.5)circle(2.4pt);
 \draw[ink] (1.15068,.5)--(1.56,.5)node[right]{Median ratio 1.151};
 \draw[rust] (1,.21333)--(1.56,.21333)node[right]{64 of 300 below parity};
 \node[anchor=west,text=ink]at(.5,1.11){Cumulative share of targets};
 \node[below,text=ink]at(1.65,-.14){Hybrid time / direct time};
\end{tikzpicture}
\caption{Empirical distribution of the 300 paired time ratios. Values to the left of the dashed line favour the hybrid procedure. The interquartile range is 1.020--1.311.}\label{fig:time}
\end{figure}

Direct recovery was faster on 236 of 300 inputs (Fig.~\ref{fig:time}). Even for the 159 targets where the hybrid path kept its initial list, the median paired ratio was 1.102. Both paths construct and certify the global spectrum, so the initial search can save time only on reconstruction. In these two passes on the shared host, that saving usually fell short of the search cost.

\clearpage
\section{Discussion and conclusion}
In the opening example the half-turn had the largest kernel, yet all four configurations came from the other angle. The rank test tells us whether the chosen determinant can restrict the search to finitely many angles. Solving the loop above each angle then separates true completions from extraneous roots and recovers the local multiplicities.

The distinction between a finite real fibre and a finite, nonempty complex fibre matters for the existence of a successful centre. For a given target the finite test settles the choice directly. If the objective is to verify a list of regular real configurations, the count certificate can bypass that choice altogether. Its upper bound can be inconclusive when a split is singular, projected roots coincide, extra real roots survive or the precision budget runs out. Exact recovery remains available for rational data with a witness, at the cost of computing quotient algebras.

The 39 empty FK stress cases point to a separate question for calibrated arms. A proof at one normalized pose says little about which configurations persist across a calibration interval. Studying that question will require explicit uncertainty bounds near workspace boundaries and a model of joint limits. Timing reconstruction and verification separately would also show where the cost of a complete count arises.

\section*{Reproducibility}
The companion archive includes both input arrays, the solver, integer certificates, per-target results, exact controls, geometry checks and paired timings. The script \texttt{replay.py} checks the certificates, \texttt{controls.py} and \texttt{paper\_checks.py} cover the algebraic tests, and \texttt{paired\_summary.py} reproduces the timing summary. The twelve-variable calculation is in \texttt{direct\_control.py}.

\section*{Acknowledgments}
The author thanks Professor Weiwei Wan for discussing the mechanism in Section~\ref{sec:examples} and clarifying how the solver chooses among the six triples.

During this work, the author used ChatGPT to explore proofs, develop and test code, and draft and revise the manuscript.

\appendix
\linespread{1.065}\selectfont
\clearpage
\section{Eliminating a triple of coupling dimension eight}\label{app:A}
\subsection{A choice determined by the links}\label{app:A1}
Throughout the argument in Appendices A--C the base and target are folded into the closing link of a real 6R chain. We assume that the set of solutions with $z_j=\exp(\ii q_j)\in\CC^\times$ is finite and nonempty, allowing singular solutions.

Two ranks play different roles. The coupling dimension $r_i$ measures the span of dual quaternions for the motion of $(i-1,i,i+1)$ and depends only on the two intervening links. The rank we wish to predict is that of the twelve-column matrix in \eqref{eq:gamma}, formed with the full elimination spaces. The following condition relates them.

\ttt{Proposition A.1.} If $r_{i-1}=r_i=r_{i+1}=8$, retain the opposite triple $(i+2,i+3,i+4)$. Its fallback matrix has column rank 12 for all but finitely many test values of $z_{i+3}\in\CC^\times$. In particular some real test angle works.

For example, the triples centred at 2, 3 and 4 depend only on links 1 through 4. If they all have dimension eight, we may retain $(5,6,1)$ for every target satisfying the fibre hypothesis. Shifting the three centres to 3, 4 and 5 gives $(6,1,2)$. In standard DH coordinates the first choice works on the open dense set where the first four twist sines and $d_2,d_3,d_4$ are nonzero. The test below also covers some parallel axes and zero offsets.

The middle of the three rank assumptions lets us identify the eliminated displacements with a Segre threefold. We first relate its defining quadrics to the actual rows of the fallback matrix, then use a free resolution to explain why the two multipliers in that matrix suffice. The remaining question is whether the retained displacements can meet the threefold at zero or infinite joint parameters for every test angle.

The two flanking rank assumptions rule out precisely these boundary intersections. When only the middle dimension is known to be eight, Criterion~A.2 in Appendix~A.7 gives a necessary and sufficient test using determinants of degree at most two.

\subsection{Computing the coupling dimensions}\label{app:A2}
Working over the complex dual numbers $\DD=\CC[\ee]/(\ee^2)$ makes the two boundary values of each joint particularly simple. An element $a+\ee b$ is a unit exactly when its primal part $a$ is nonzero. A $2\times2$ matrix over $\DD$ represents a dual quaternion, with eight coordinates over $\CC$. In this representation the quaternion units for the $x$ and $z$ directions are
\[
 E_x=\begin{pmatrix}0&-\ii\\-\ii&0\end{pmatrix},\qquad
 E_z=\diag(-\ii,\ii),\qquad E_y=E_zE_x .
\]
Quaternion conjugation becomes the adjugate, and a real rotation $r$ followed by a translation $p$ has representative $r+\ee p r/2$ with $p$ pure. On the Study quadric the determinant has zero dual part. Wherever its primal part is nonzero we can normalize the determinant to one and recover $p$ by multiplying the dual part on the right by twice the inverse of the primal part. Projective equality there is exactly equality of displacements.

The joint pencil and a standard DH link are, up to nonzero complex factors,
\[
 D(z)=\diag(z_0,z_1),\qquad z=[z_0:z_1]\in\PP^1,
\]
\[
 F_j=\left(I+\frac{\ee}{2}(a_jE_x+d_jE_z)\right)
 \left(\cos\tfrac{\alpha_j}{2}\,I+\sin\tfrac{\alpha_j}{2}\,E_x\right).
\]
Here $z_1/z_0=\exp(\ii q)$, distinct from the real half-angle coordinate of Section~\ref{sec:selection}. At zero and infinity the pencil becomes a coordinate projector $P_s=e_s e_s\tr$, $s=0,1$. Neither projector represents a finite complex angle. Since changing the end frames acts invertibly and changing joint phases merely rescales the pencil coordinates, local DH frames remain available even at the closing link.

Expanding the three joint pencils at centre $i$ gives the eight matrices
\[
 P_s F_{i-1}P_j F_i P_t,\qquad s,j,t\in\{0,1\}.
\]
Vectorizing them gives the $8\times8$ coupling matrix of \cite{bonds} in a diagonal joint basis. Its columns split into four blocks indexed by $(s,t)$, so $r_i=8$ precisely when each pair of middle-index entries spans $\DD$.

If neither neighbouring pair is parallel, the resulting DH test has a short form. With $b_j=a_j/\sin\alpha_j$ it reads
\[
 r_i=8\quad\Longleftrightarrow\quad
 d_i\ne0\quad\text{or}\quad b_{i-1}^2\ne b_i^2.
\]
Exactly one parallel pair gives rank eight, while two give rank at most four. As a simple illustration of the formula, for two right-angle twists and zero intermediate offset the test reduces to comparing absolute link lengths. Equal lengths lower the coupling dimension, although the elimination matrix may still reach rank twelve.

\subsection{The local ranks and the two halves of the loop}\label{app:A3}
For a unit $u=u_0+\ee u_1$ write $\lambda(u)=2u_1/u_0$, so $\lambda(uv)=\lambda(u)+\lambda(v)$. With signs $\sigma,\tau\in\{+1,-1\}$ denoting row and column 0 or 1, a nonparallel DH link has
\[
 \lambda((F_j)_{\sigma\tau})=
 -\ii\sigma d_j+b_j\cos\alpha_j-\sigma\tau b_j .                 \tag{A.1}
\]
Multiplying the matrices in Appendix~A.2 gives (A.1) with all four primal entries nonzero. For fixed outer signs, dependence of the two middle-sign products over $\CC$ is equivalent to equality of their $\lambda$ values. Their difference is $-2(\sigma b_{i-1}+\ii d_i+\tau b_i)$, which gives the DH test by separating real and imaginary parts.

For a parallel pair, orienting the axes alike makes the diagonal entries units and the off-diagonal entries nonzero pure duals, since the axes are distinct. With one parallel pair each block contains a unit and a pure dual. With two, each diagonal block has dimension at most one and the off-diagonal blocks contain only pure duals.

Finiteness rules out two geometries used below. Coincident neighbours would allow one joint to compensate directly for the other. Four consecutive concurrent or parallel axes would confine their relative motion to a three-dimensional group, respectively spherical rotations or planar motions. Fixing the other two joints at a complex solution would then leave at most three local equations in four variables, contradicting isolation by the local dimension theorem.

From here on we retain $(1,2,3)$ by cyclic relabelling. With $x=z_1$, $m=z_2$, $y=z_3$, the two displacements are
\[
 X=D(x)F_1D(m)F_2D(y),\qquad
 Y=\ad\!\left(F_3D(u)F_4D(v)F_5D(w)F_6\right),                  \tag{A.2}
\]
where $(u,v,w)=(z_4,z_5,z_6)$ and $F_6$ includes the target. Closure on the torus means $[X]=[Y]$ in $\PP^7$. Since we assume $r_5=8$, the eight coordinates of $Y$ are an invertible linear transformation of those of $u\otimes v\otimes w$. The projective image $S$ is therefore the Segre threefold $(\PP^1)^3$.

In what follows, \emph{generic $m$} excludes only finitely many values. For such $m$ each entry of $F_1D(m)F_2$ is nonzero in $\DD$, as seen from the two terms in that entry even when both links join parallel axes. Hence $[X]$ defines a morphism on $\PP^1_x\times\PP^1_y$ by sections of $\OO(1,1)$.

In this labelling the flanking hypotheses are $r_4=r_6=8$. The dimension of the retained triple itself is unrestricted.

\subsection{Identifying the UFCA rows with the Segre quadrics}\label{app:A4}
It is important to identify the row space here. Agreement on the ordinary configurations alone would leave the matrix rank undetermined.

Suppose $r+\ee h$ represents a displacement with translation $p$ and third rotation column $U$. For a unit representative $h=pr/2$ and $U=rE_z\bar r$. Adjoining the constant to the coordinates of \cite{wan} gives
\[
 1,\quad U,\quad p,\quad p\cdot p,\quad p\cdot U,\quad
 p\times U,\quad (p\cdot p)U-2(p\cdot U)p .
\]
Multiplication by the primal norm makes these functions homogeneous quadrics. Their representatives in order are $r\bar r$, $rE_z\bar r$, $2h\bar r$, $4h\bar h$, the $z$ component of $2\bar r h$, the vector part of $2hE_z\bar r$, and $-4hE_z\bar h$. The last identity uses $pUp=(p\cdot p)U-2(p\cdot U)p$.

Right multiplication by $\diag(t,t^{-1})$ rotates the end frame while fixing $(p,U)$, so the quadrics have weight zero. Four coordinates have each weight, giving 16 weight-zero products and 15 independent classes modulo the Study equation. To check independence of the displayed functions, separate degrees in $p$ and vary the unit vector $U$. In degree two the map $U\mapsto (p\cdot p)U-2(p\cdot U)p$ is invertible for real $p\ne0$. In degree one the identity matrix and the three skew matrices are independent. Together with the constant and the coordinates of $U$ this accounts for the whole space.

The two loop arrangements now have distinct roles. In the first, $XF_3$ and $YF_3$ have $u$ as the variable right end on the eliminated side. In the second, $\ad(X)\ad(F_6)$ and $\ad(Y)\ad(F_6)$ play the same role with $w$. At either end a quadric vanishes on $S$ exactly when all its Fourier coefficients on the dense torus vanish. The constant coefficient determines the subtracted constant, and the other coefficients specify the full left null space. The Study equation vanishes on $X$ as well.

In tensor coordinates the ideal of $S$ is generated by the $2\times2$ minors of its three flattenings. A minor exchanges one index between distinct columns, so at least two indices vary between the factors. At least one of $u,w$ must therefore occur with both signs. Each minor has weight zero at one of the two ends, and the two arrangements together give the entire quadratic row space on $X$. For fixed $m$, clearing the norm denominator contributes $xy$ up to a nonzero constant in affine coordinates, giving bidegree $(2,2)$.

We can also count the rows before restriction. The 16 weight-zero products restrict on $S$ to the full nine-dimensional space of bidegree $(2,2)$ in the two other factors times the product of the two end coordinates. Of the seven relations, one is the Study equation. This leaves six elimination rows per arrangement and, after applying both multipliers, 24 rows in total.

\subsection{Why the two multipliers in the fallback suffice}\label{app:A5}
For fixed generic $m$ write $Q=\PP^1_x\times\PP^1_y$ and $f=[X]\colon Q\to\PP^7$. Ordering the merged coefficient array $H$ by $(1,x,x^2)\otimes(1,y,y^2)$, the two row blocks of
\[
 \Gamma(m)=\begin{bmatrix}H&0\\0&H\end{bmatrix}
\]
are the coefficients after multiplication by $x_0$ and $x_1$ in homogeneous coordinates. Each zero block has three columns. We prove
\[
 \rk\Gamma(m)=12\quad\Longleftrightarrow\quad f(Q)\cap S=\varnothing.       \tag{A.3}
\]
An intersection gives a nonzero evaluation vector of the twelve monomials of bidegree $(3,2)$ in the kernel. The implication holds even at a boundary point because the monomials are homogeneous in each pair.

The converse requires a degree bound. Disjointness implies that the restricted quadrics have no common zero, but we must show that multiplying them by linear forms in $x$ already spans the required space. For this we use the graded resolution of the Segre threefold \cite{brown}
\[
 0\longrightarrow\OO(-6)\longrightarrow\OO(-4)^9
 \longrightarrow\OO(-3)^{16}\longrightarrow\OO(-2)^9
 \longrightarrow\OO\longrightarrow\OO_S\longrightarrow0 .
\]
The shifts can be read from the section ring. All sections of $\OO(n,n,n)$ for $n\ge0$ are sums of products of degree-one sections, and the product formula gives vanishing of intermediate cohomology for every integer $n$. The ring is therefore Cohen--Macaulay of codimension four. Its canonical sheaf $\OO(-2,-2,-2)$ gives a canonical module shifted by $-2$, so the ring is Gorenstein. There are $36-27=9$ independent quadratic generators. Self-duality with last shift 6 and minimality force the middle shift to be 3, and the alternating sum of ranks gives 16.

When $f(Q)$ misses $S$, the resolution is locally split along the image and remains exact on pullback. Each $\OO(1)$ pulls back to $\OO(1,1)$. Twisting by the desired bidegree $(3,2)$ yields
\[
 \begin{split}
 0\longrightarrow\OO(-3,-4)&\longrightarrow\OO(-1,-2)^9
 \longrightarrow\OO(0,-1)^{16}\\
 &\longrightarrow\OO(1,0)^9\longrightarrow\OO(3,2)\longrightarrow0 .
 \end{split}
\]
Let $K$ be the kernel of the last nonzero map and $L$ the kernel of the surjection $\OO(0,-1)^{16}\to K$. The product formula for cohomology gives $H^2(\OO(-1,-2))=0$. As $Q$ has dimension two, $H^3(\OO(-3,-4))=0$, so $H^2(L)=0$. Next $H^1(\OO(0,-1))=0$ implies $H^1(K)=0$.

Consequently the global sections of $\OO(1,0)^9$ map onto the twelve-dimensional space $H^0(Q,\OO(3,2))$. Appendix~A.4 identifies the image with the row span of the fallback matrix. This establishes (A.3) even when some restricted quadrics are dependent. \hfill$\square$

The exceptional angles have a simple bound. Once a maximal minor is nonzero as a function of $m$, clearing the denominator in each row gives a polynomial of degree at most 24. Hence there are at most 24 failing angles per turn, in agreement with the finite test of Section~\ref{sec:selection}.

\subsection{Excluding intersections between opposite end joints}\label{app:A6}
\ttt{Four-joint lemma.} If $x$ and $u$ are boundary parameters, equality in (A.2) is impossible for generic $m$, even allowing $y$ on the boundary. This assertion does not require a coupling-rank assumption.

\ttt{Proof.} With $D(x)=P_s$ and $D(u)=P_t$, column $t$ of $YF_3$ vanishes. Matching the corresponding entry of $XF_3$ requires
\[
 \sum_{i,j=0}^1 a_i B_{ij}c_j\,m_i y_j=0\text{ in }\DD,\qquad
 a_i=(F_1)_{si},\quad B=F_2,\quad c_j=(F_3)_{jt}.                 \tag{A.4}
\]
Here $a_i,c_j$ name local entries. Separating primal and dual parts produces a $2\times2$ matrix acting on $y$, linear in $m$. A projective solution for generic $m$ would make the determinant vanish identically. Such a pencil has either a common kernel line or a common image line, since two rank-one matrices with independent left factors and independent right factors have an invertible sum.

Consider first a common kernel vector $y$. If both coordinates are nonzero, then $a_i(BD(y)c)_i=0$ for both $i$. Each $a_i$ is nonzero in $\DD$, so both entries of $BD(y)c$ have zero primal part. This contradicts primal invertibility of $BD(y)$ and the nonzero primal vector of $c$. If $y$ is a coordinate point $j$, both products $a_iB_{ij}c_j$ must vanish. For $c_j$ a unit, choose $i$ with $B_{ij}$ a unit. For $c_j$ pure dual, link 3 joins parallel axes. At least one of links 1 and 2 then joins nonparallel axes by Appendix~A.3. Thus one can choose $i$ with $a_i,B_{ij}$ both units. Both cases give a nonzero product.

If the pencil has a common image, all four coefficients $a_iB_{ij}c_j$ must lie on one complex line in $\DD$. A mixture of parallel and nonparallel links instead produces both a unit and a nonzero pure dual. Along the index path $s,i,j,t$, matching signs at every parallel link gives a unit and switching at exactly one gives a pure dual. The nonparallel link allows either transition, so the prescribed endpoints can always be met.

If all links join nonparallel axes, equality of all four $\lambda$ values in (A.1) forces the coefficients of the two inner signs and their product to vanish. With outer signs $\sigma,\tau$ these coefficients are
\[
 -\sigma b_1-\ii d_2,\qquad -\tau b_3-\ii d_3,\qquad -b_2 .
\]
For real data this gives $a_1^{\rm DH}=a_2^{\rm DH}=a_3^{\rm DH}=d_2=d_3=0$, forcing four consecutive axes to be concurrent in violation of Appendix~A.3. \hfill$\square$

The proof used only the zero entry (A.4). This observation will let us reuse the exclusion in Appendix~B even at boundary points that do not lift to joint parameters.

\subsection{The remaining boundary and the sharper criterion}\label{app:A7}
For generic $m$, an intersection in (A.3) with $x,y$ both interior would have nonzero determinant and force the other joints into the torus as well. Finiteness excludes this possibility. Suppose first that $D(x)=P_s$. Since $\det X=0$, one of $u,v,w$ must be on the boundary.

At a boundary value of $w$, $Y$ has the form $(\ad F_6)e_j R$ for some row $R$ over $\DD$. Its column factor has two nonzero entries. If $X$ has a nonzero primal part, $R$ contains a unit, so $Y$ cannot have just row $s$ nonzero. For generic $m$, a purely dual $X$ requires axes 1, 2 and 3 all parallel. Every entry of $F_1D(m)F_2$ is generically a unit unless both links join parallel axes. When $X$ is purely dual, axis 6 cannot also be parallel by Appendix~A.3, so both entries of the column factor are units and the same exclusion holds.

The four-joint lemma also excludes boundary $u$, leaving only the middle parameter $D(v)=P_k$. Support of $Y$ on row $s$ requires
\[
 (F_5D(w)F_6)_{ks}=0\quad\text{in }\DD .                         \tag{A.5}
\]
All factors other than $P_k$ are invertible, so this is the condition that $\ad(F_5D(w)F_6)e_{1-k}$ be supported on coordinate $s$. When $r_6=8$, the two coefficients in (A.5) are independent over $\CC$, making the equation impossible. Reversing the chain exchanges the two ends, and $r_4=8$ excludes a boundary $y$ in the same way. By (A.3) this establishes Proposition~A.1. \hfill$\square$

\ttt{Criterion A.2.} Suppose only $r_5=8$ with the standing finiteness and existence assumptions. For each $(k,s)$ solve (A.5) for an interior projective $w$. There is at most one, since the coefficient pair cannot both vanish for distinct neighbouring axes. Ignore pairs with no such $w$. For each remaining pair form the determinant of four columns over $\CC$, using the four coordinates of row $s$ of each matrix in (A.2).
\[
 X(P_s,m,P_0),\quad X(P_s,m,P_1),\quad
 Y(P_0,P_k,w),\quad Y(P_1,P_k,w).
\]
Here projector notation specifies the diagonal factor. To test the other end, reverse and invert the joint variables in each triple and use the links
\[
 (\ad F_2,\ad F_1,\ad F_6,\ad F_5,\ad F_4,\ad F_3).
\]
 The triple attains rank 12 at some test angle if and only if none of the resulting binary quadratics is identically zero. A list with no determinants passes this test.

\ttt{Proof.} By Appendix~A.3 and $r_5=8$, each pair spans a projective line for generic $m$. The two lines meet exactly at a determinant zero. Since the two ends exhaust the boundary cases, a persistent intersection would require a finite union of these zero sets to cover the parameter line. That happens precisely when one determinant vanishes identically. \hfill$\square$

\subsection{Two rank profiles}\label{app:A8}
For the shared-angle example in Section~\ref{sec:examples}, the base and target are the identity and the standard DH parameters are
\[
 a=(1,1,0,0,2,1),\qquad d=0,\qquad
 \alpha=\tfrac{\pi}{2}(1,1,1,1,1,0).
\]
The dimensions $(8,6,8,4,8,8)$ give a run of three eights at $(5,6,1)$, certifying the choice $(2,3,4)$. The choice $(3,4,5)$ illustrates why the middle dimension alone is insufficient. Its eliminated centre~1 has dimension eight, yet two determinants in Criterion~A.2 vanish identically and the maximal rank is ten. Conversely, $(1,2,3)$ succeeds despite the deficient neighbour at centre~4. The four determinants are proportional to $(m+1)(m+7)$ or $(m+1)(7m+1)$ in the affine coordinate of the reversed test.

In a second example every neighbouring pair is skew. With identity target and base and all twists equal to $\pi/2$, the link data are
\[
 a=(-1,-2,-2,2,-2,1),\qquad d=(5,-2,1,-1,4,-1).
\]
The joint angles $(0,0,0,\pi/2,\pi,\pi/2)$ give exact closure and geometric Jacobian determinant 60 with angular rows first. All six coupling ranks are eight. Independently of either criterion, direct evaluation of the six fallback matrices at the middle-angle cosine and sine $(3/5,4/5)$ gives rank 12 in each case. Thus each individual joint has only finitely many possible values, since a genuine solution forces a maximal minor to vanish. This certifies a nonempty finite fibre without assuming Proposition A.1.

The script \texttt{UFCA\_general\_check.py} (Python~3, SymPy~1.14) constructs the 14-function elimination and the pullbacks of the tensor minors separately. Over the 27 triquadratic coefficients the two row spaces agree, with dimensions 8 and 6 for $(2,3,4)$ and $(3,4,5)$ in the first example and 8 for $(1,2,3)$ in the second.

If exactly two centres have dimension below eight, only an opposite pair can interrupt every run of three eights. The difficulty for a lower-dimensional eliminated triple is that the coordinate change from $Y$ to the embedded Segre threefold may cease to be invertible. The next two appendices replace it with equations adapted to the smaller span.

\clearpage
\section{Loops with coupling dimensions six and eight}\label{app:B}
\subsection{Two ways a projection can fail}\label{app:B1}
At dimension six a triple still moves in three parameters, but its projective image need no longer determine those parameters everywhere. This loss of information is the main difference from Appendix~A. We keep the cyclic indexing, the complex joint torus $(\CCc)^6$ and the full left null spaces used there.

\ttt{Proposition B.1.} Suppose that the complex solution set is finite and nonempty and that $r_i\in\{6,8\}$ for every $i$. At least one centre succeeds for all but finitely many middle angles. In particular, this holds if all six dimensions are six.

The dimension hypothesis allows individual parallel pairs and intersections. It excludes a triple of parallel or concurrent axes, including triples across the closing link. For the geometry of the six-dimensional coupling space see \cite{bonds2,bennett}. Here we need equations that also describe what happens where the parametrization fails.

The proof turns on the parity of the centres. After identifying the rank test with disjointness in Appendices~B.2--B.4, we follow an intersection as the middle angle varies. If a retained joint is on the boundary and the retained triple has dimension six, all three centres of that parity must have dimension six. If the intersection represents an invertible displacement with no joint parameters, the three centres of the opposite parity must have dimension six.

These restrictions leave only a few cyclic patterns. In Appendices~B.8--B.11 we compare the signs of the DH data at successive centres. The surviving patterns would allow a continuous family of configurations, contrary to finiteness. Appendix~B.12 gives an exact example in which all six dimensions are six.

\subsection{Coordinates and local ranks}\label{app:B2}
For a matrix $P+\ee H$ over $\DD=\CC[\ee]/(\ee^2)$ the Study equation sets the dual coefficient of its determinant to zero. A nonzero primal determinant then identifies a displacement up to complex scale. In the diagonal spin basis the joint and standard DH factors are
\[
 E_x=\begin{pmatrix}0&-\ii\\-\ii&0\end{pmatrix},\quad
 E_z=\diag(-\ii,\ii),\quad D(z)=\diag(z_0,z_1),
\]
\[
 F_j=\left(I+\tfrac{\ee}{2}(a_j E_x+d_jE_z)\right)
       \left(\cos\tfrac{\alpha_j}{2}I+\sin\tfrac{\alpha_j}{2}E_x\right).
\]
As in Appendix~A.2, $z_1/z_0=\exp(\ii q)$, the two boundary values are $P_0,P_1$, and conjugation is the adjugate. All spans and ranks are over $\CC$. We will repeatedly choose local DH frames, shift phases and reverse axes. These changes preserve the rank test up to reparametrizing the angle. The frame changes normalize axial rotations, preserve Study and either preserve or interchange the two end weights. Phase shifts and inversions act invertibly on the full spaces of homogeneous binary forms.

It is convenient to call $\la(u)=2u_1/u_0$ the slope of a unit $u=u_0+\ee u_1$ because it adds under multiplication. For a nonparallel link write $b_j=a_j/\sin\alpha_j$ and $f_j=b_j\cos\alpha_j$. With row and column signs $\sigma,\tau=+1,-1$ for indices $0,1$, (A.1) becomes
\[
 \la((F_j)_{\sigma\tau})=f_j-\ii\sigma d_j-\sigma\tau b_j.       \tag{B.1}
\]
Each cell $(s,t)$ of $T_i(z)=F_{i-1}D(z)F_i$ accounts for a pair of the eight columns $P_s F_{i-1}P_j F_i P_t$. The four pair ranks sum to $r_i$. When both links are nonparallel the slopes in a cell differ by $-2(\sigma b_{i-1}+\ii d_i+\tau b_i)$, so
\[
 r_i=6\quad\Longleftrightarrow\quad d_i=0,\qquad
 |b_{i-1}|=|b_i|\ne0
\]
for such links. In this case two opposite cells, called \emph{low cells}, have dimension one and the other two have dimension two. A low cell is a unit times a linear form with a unique interior zero, whereas a \emph{full cell} never vanishes in $\DD$.

The parallel cases follow from the unit diagonals and pure dual off-diagonals in Appendix~A.3. One parallel link gives dimension eight and two give dimension four. For two nonparallel links the only dimension-four possibility is $a_{i-1}=a_i=d_i=0$.

\subsection{Elimination at dimension six}\label{app:B3}
We retain $(1,2,3)$ with parameters $(x,m,y)$ and eliminate $(4,5,6)$ with parameters $(u,v,w)$. The matrices in their respective frames are
\[
 X=D(x)T_2(m)D(y),\qquad N=F_6 X F_3,\qquad
 Z=D(u)T_5(v)D(w).
\]
Closure on the torus is $[N]=[\ad Z]$, or $[X]=[Y]$ with $Y=\ad(F_3 Z F_6)$. Write $S_5$ for the projective closure of the image of $Z$. For generic $m$ every entry of $T_2(m)$ is a unit, since its two links are not both parallel. Thus $(x,y)\mapsto [X]$ is an embedding of a quadric surface by forms of bidegree $(1,1)$.

The weight argument in Appendix~A.4 applies before any assumption about the dimension of the image. In the frame of $Z$ the first arrangement pairs coordinates from different columns, the other from different rows. At either end the 16 products span a space of dimension 15 modulo Study. Dividing by the primal determinant gives the constant function together with
\[
 U,\quad p,\quad p\cdot p,\quad p\cdot U,\quad p\times U,\quad
 (p\cdot p)U-2(p\cdot U)p .
\]
where $p$ is translation and $U$ the rotated end direction. By the Fourier coefficient argument in Appendix~A.4 the full left null spaces recover all weight-zero quadrics vanishing on $S_5$ at the respective ends. Clearing the norm on the retained side gives bidegree $(2,2)$ before multiplication by $x_0,x_1$.

For $r_5=6$ we may exchange indices so that $A,D$ describe the two low cells along fixed units. In each full cell, inverting the matrix of its two coefficient columns gives a two-vector, denoted by $B$ or $C$. In these coordinates
\[
 (A,B,C,D)=(u_0w_0 L(v),\,u_0w_1v,\,u_1w_0v,\,u_1w_1 M(v)).
\]
Besides the two linear low-cell conditions, the equations are
\[
 B\wedge C=0,\qquad AD-L(B)M(C)=0.                         \tag{B.2}
\]
Both quadrics have weight zero at each end. Where $B=bv$, $C=cv$ and $bcL(v)M(v)\ne0$, the array with entries $A/L(v),b,c,D/M(v)$ has rank one, recovering the outer parameters. This open set is dense even if $L$ and $M$ are proportional. Each component cut out by the two quadrics in $\PP^5$ has dimension at least three. In the complement with $B,C\ne0$, the direction $v$ is fixed at a root and $AD=0$, leaving dimension at most two. If either vector vanishes, $AD=0$ again leaves at most planes.

To check that the two quadrics exhaust the independent relations in degree two, group the 21 products by the exponents of $u_1,w_1$ in the parametrization. The dimensions of the resulting spans in the middle variable are
\[
 \begin{pmatrix}1&2&3\\2&3&2\\3&2&1\end{pmatrix}.
\]
The four corners use $L^2$, $M^2$ or all binary quadratics. At an edge midpoint both multiples of one nonzero form occur, and products of $B$ with $C$ already span the centre. The dimensions sum to 19 whether or not the low forms are proportional.

A limit illustrates why we must work with the closure. After a middle-basis change and scaling, take $L(v)=v_0$ and $M(v)$ equal to $v_0$ or $v_1$. With $u=(1,t^2)$, $v=(t,1)$ and $w=(1,t)$, dividing the parametrization by $t$ gives the limit $(1,(0,1),(0,0),0)$ as $t\to0$. No parameter triple produces this point, since $B$ forces $v=[0:1]$ whereas $A=1$. In Appendix~B.5 we handle such points by examining which rows and columns can be nonzero.

\subsection{Rank twelve is equivalent to disjointness}\label{app:B4}
For this step only $r_2,r_5\in\{6,8\}$ are needed. At generic $m$, the full fallback has rank 12 precisely when the retained surface misses the transformed eliminated variety. As in (A.3), an intersection supplies a nonzero kernel vector by evaluation in bidegree $(3,2)$, even on the boundary. To establish the reverse implication we must account for the two linear conditions on the low cells.

\ttt{Dimension six.} The map $\Phi(\xi)=\ad(F_6(T_{2,ij}(m)\xi_{ij})_{ij}F_3)$ is injective on the four-dimensional space of arrays $\xi$. Denote the pulled-back low-cell conditions by $\ell_1,\ell_2$. On the six-space, Study is a nonzero combination of (B.2). An invariant at both ends can use only $AD$ and the four products $B_i C_j$. Substitution leaves the two relations (B.2), and the dual determinant cross-term of the full cells is a nonzero polynomial. Choosing a complementary combination $R$ leaves the three conditions $\ell_1,\ell_2,R$ of bidegrees $(1,1),(1,1),(2,2)$ on the retained surface.

For a low cell $j$, multiplying its condition by any coordinate of another cell gives a row combination by Appendix~B.3. Let $V_j$ be the inverse image under $\Phi$ of the space supported on cell $j$ alone. Since the image of $\Phi$ contains no nonzero purely dual matrix, $\dim V_j\le1$. Moreover, a rank-one array cannot belong to $V_j$. Interior parameters would give an invertible matrix, while at the boundary the outer column or row of the bridging link has two nonzero entries in $\DD$ and the other factor contains a unit because the $T_{2,ij}$ are units. Either way, a single cell cannot support the image.

To see the consequence for a kernel vector $w_{ab}$, form the symmetric matrices $(H_s)_{ij,kl}=w_{s+i+k,j+l}$ for $s,i,j,k,l\in\{0,1\}$. The product equations place $H_0\ell_j$ and $H_1\ell_j$ in $V_j$, using coefficient columns. After reshaping, the second row of the first array equals the first row of the second. Any generator of $V_j$ has independent rows, so both arrays must vanish. In particular $w$ annihilates every multiple of the two linear forms in degree $(3,2)$ as well as $x_0R,x_1R$.

If the sections have no common point, the Koszul complex twisted by $(3,2)$ is exact. Its first two terms, $\OO(-1,-2)$ and $\OO(1,0)\oplus\OO(0,-1)^2$, have vanishing second and first cohomology, respectively. The multiples therefore span all sections of $\OO(3,2)$ and the kernel is zero.

\ttt{Dimension eight.} Here $S_5$ is the embedded Segre threefold. The row identification and resolution in Appendices~A.4--A.5 apply directly, since the flanking ranks are used only later to exclude boundary intersections.

\subsection{Boundary obstruction}\label{app:B5}
If the rank test fails identically, some irreducible component of the projective intersection dominates the $m$-line. We begin with a component on which a retained parameter lies on the boundary, say $x=P_s$. The case of two interior retained parameters is treated in Appendix~B.7.

The primal determinant of $Z$ must vanish. When $r_5=8$ the Segre embedding supplies projective joint parameters. When $r_5=6$, label the low cells $A,D$ as in (B.2). If $B=bv,C=cv$ are both nonzero, the primal determinant is a nonzero constant times $bc\,v_0v_1$ by the determinant identity on the dense parametrized set and the equation for $AD$. Therefore $v$ is a projector. Both $L(v),M(v)$ are nonzero there, and (B.2) gives a lift with $u,w$ interior.

If either vector vanishes, $AD=0$ confines $Z$ to a single row or column. This is where a lift may be missing, as in the limit in Appendix~B.3.

For column support $Z=ZP_t$ we have $Y=(\ad F_6)P_{1-t}(\ad Z)(\ad F_3)$. Both entries of the column factor $(\ad F_6)e_{1-t}$ are nonzero and the row factor contains a unit because $X$ has nonzero primal part. Hence $Y$ cannot be supported on row $s$ alone. For row support $Z=P_t Z$, the identity $(\ad Z)e_t=0$ implies $(YF_3)e_t=0$. Matching $X$ would require
\[
 (F_1D(m)F_2D(y)F_3)_{st}=0 \quad\text{in }\DD.               \tag{B.3}
\]
This is precisely the entry condition (A.4). The common-kernel and common-image arguments in Appendix~A.6 rule it out for generic $m$ using only the three links in (B.3). No parametrization of $Z$ enters that argument.

The only remaining boundary parameter is $v=P_k$, with $u,w$ interior. Matching the zero row of $X$ forces $T_6(w)_{ks}=0$ and hence $r_6=6$. Once $w$ is fixed, row $s$ of $Y$ traces a projective line as $u$ varies. Taking the adjugate of $T_4(u)P_k T_6(w)$ gives the two entries of that row, up to opposite signs,
\[
       (T_4(u))_{1-j,k}\,(T_6(w))_{k,1-s},\qquad j=0,1.        \tag{B.4}
\]
The last factor is a unit. The line is genuine since $F_3$ is invertible and both entries of $F_4 e_k$ are nonzero. A boundary $y$ gives the reversed assertion with $r_4=6$. These dimension conclusions use $r_4,r_6\in\{6,8\}$, also true in the two mixed splits of Appendix~C.7.

\subsection{Consequences of the boundary obstruction}\label{app:B6}
Suppose $r_2=6$ and denote its low cell in row $s$ by $(s,j)$. As $m$ varies, the lines traced by row $s$ of $X$ connect the fixed coordinate point of the low cell to a moving point in the full cell. They form a pencil in a plane in $\PP^3$. A fixed line meeting its generic member must either contain the fixed point or lie in the plane. In the former case (B.4) requires $T_4(u)_{j,k}=0$. In the latter, the values of $T_4(u)_{1-j,k}$ lie on a complex line. Both alternatives force $r_4=6$. The same reasoning from the opposite end gives the first parity restriction, $r_2=r_4=r_6=6$.

At a dimension-six centre define $\delta_i=-b_{i-1}/b_i\in\{1,-1\}$. In a low cell the column sign is $\delta_i$ times the row sign. Reversing an axis changes the two incident $b$ signs and preserves $f$. When three centres of one parity have dimension six, reversing axes of the opposite parity can therefore make their three $\delta$ values equal to their product. Write
\[
 g_i=f_{i-1}+f_i,\qquad h_i=f_{i-1}-f_i,\qquad D_i=d_{i-1}.
\]
Every nonzero low entry has slope $g_i-\ii\sigma D_i$. The following table records the slopes of the two indicated unit entries when one low cell is zero.
\[
\begin{array}{c|c|c|c}
 \delta_i &\text{zero cell}&\text{first slope}&\text{second slope}\\ \hline
 -1&01&00:\ h_i-\ii D_i&11:\ -h_i+\ii D_i\\
 -1&10&00:\ -h_i-\ii D_i&11:\ h_i+\ii D_i\\
 +1&00&01:\ h_i-\ii D_i&10:\ -h_i+\ii D_i
\end{array}                                                     \tag{B.5}
\]
With $p=\tan(\alpha_{i-1}/2)$ and $q=\tan(\alpha_i/2)$ the three roots are $-q/p$, $-p/q$ and $1/(pq)$. Substituting into (B.1) yields (B.5). At sign $-1$ the two low cells vanish together precisely for $h_i=0$. Conjugation with simultaneous exchange of the indices at both ends supplies the remaining signs.

\ttt{Boundary equalities.} For $\delta_2=\delta_4=\delta_6=-1$ choose the low cell $01$ of $T_2$. For $x=P_0$, (B.4) has $k=1$ and the line must lie in the plane because $T_4(u)_{11}$ is full. Comparing slopes gives the first equality below. For $y=P_1$ use $T_4(u)_{10}=0$ and $(T_4)_{00}(T_6)_{01}$ to obtain the second.
\[
\begin{array}{ll}
 x:\quad g_2-\ii D_2=g_4-\ii D_4+h_6+\ii D_6,\\
 y:\quad g_2-\ii D_2=g_6-\ii D_6-h_4-\ii D_4 .
\end{array}                                                       \tag{B.6}
\]
For signs $+1$, the line must contain the fixed point since the other cell is full. Both ends give $g_2-\ii D_2=-h_4+\ii D_4+h_6-\ii D_6$.

For example with $x=P_0$ and positive signs, $k=0$. The fixed line must contain the low point at column 0, requiring $(T_4)_{00}=0$. Its other factor is $(T_6)_{10}$ at $(T_6)_{00}=0$. Adding the two slopes from (B.5) gives the displayed formula.

\subsection{Invertible points without a lift}\label{app:B7}
Now suppose $x,y$ are generically interior. Since a lift for generic $m$ would yield infinitely many solutions, $r_5$ must be six. In (B.2) both vectors are nonzero and $v$ is interior, so a lift can fail only at a zero of a low form. For instance, $L(v)=0$ forces $AD=0$. If $M(v)\ne0$, points with $A=0,D\ne0$ lift and the exceptional points lie in the plane $D=0$, including its locus $A=D=0$. When both forms vanish, either plane is possible. In each plane one low coordinate is free, the other vanishes, and the directions of $B,C$ are fixed.

In the $N$ frame an exceptional plane prescribes a zero entry $N_{s,t}$ corresponding to a low cell $(t,s)$ of $T_5$ at its zero. Its other entries are scalar multiples of fixed units. This follows by taking the adjugate, since the free low coordinate has a fixed slope. We can use a single plane on a dominating component.

Projectivity lets us specialize $m$ to each projector $P_j$ on the closure of the retained component in $(\PP^1)^3$. The matrix $X$ remains nonzero there because $F_1,F_2$ are not both parallel links and every entry of $F_1P_jF_2$ is nonzero in $\DD$. The matrix
\[
             N=T_1(x) P_j T_3(y)
\]
has nonzero primal part because the exceptional plane contains no purely dual point. Each factor column or row therefore contains a unit. As every entry of $N$ is either zero or a unit, the same holds for the components of these factors. Consequently $N_{s,t}=0$ forces $(T_1)_{s,j}=0$ or $(T_3)_{j,t}=0$. A triple of dimension six can provide such a zero for only one $j$, and a triple of dimension eight for neither. Covering both projectors now forces $r_1=r_3=r_5=6$. Moreover, $\sigma_s=\delta_5\sigma_t$ and the signs $\delta_1\sigma_s,\delta_3\sigma_t$ must be opposite, giving $\delta_1\delta_3\delta_5=-1$.

Normalize the three odd signs to $-1$. By conjugation we may assume $N_{01}=0$, the plane arising from $(T_5)_{10}=0$. Its $00,11,10$ slopes when nonzero are
\[
         h_5+\ii D_5,\qquad -h_5-\ii D_5,\qquad g_5+\ii D_5.      \tag{B.7}
\]
This uses (B.5) and the adjugate. In particular it applies when the two low forms vanish at the same parameter.

\subsection{Restrictions imposed by an exceptional plane}\label{app:B8}
With the sign normalization of Appendix~B.7, denote the entries $00,01,10,11$ of $T_j$ by $A_j,B_j,C_j,E_j$. At a generic invertible point in the plane,
\[
            A_1 B_3 m_0+B_1 E_3 m_1=0.
\]
The full cells $A_1,E_3$ are nonzero in $\DD$. If $B_1,B_3$ are nonzero, both are units. The displayed equation then implies that $A_1,E_3$ are either both units or both purely dual. For the first case we use
\[
                    N_{00} E_3=m_0 A_1\det T_3.
\]
When $A_1,E_3$ are units and $B_1,B_3$ are nonzero, comparing the slopes on the two sides gives
\[
 h_5+\ii D_5=g_1-g_3-\ii D_1+\ii D_3.                         \tag{B.8}
\]
If one of $B_1,B_3$ vanishes, both do since $A_1,E_3$ never vanish as dual numbers. In this triangular case
\[
 h_5+\ii D_5=h_1+h_3-\ii D_1-\ii D_3.                         \tag{B.9}
\]
The apparent third possibility, that both $A_1,E_3$ are generically pure dual, would make $x,y$ constant since each primal entry has a unique zero. Varying $m$ in the zero-entry equation would then force both coefficients to vanish in $\DD$, impossible with $B_1,B_3$ units. Only (B.8) and (B.9) remain.

\ttt{Endpoints when all offsets vanish.} At $m=P_0$ one has $B_3=0$ and at $m=P_1$ one has $B_1=0$, by the full cells used in Appendix~B.7. Comparing $N_{10}$ if nonzero, and otherwise the surviving diagonal, gives
\[
\begin{array}{r|cc}
 & N_{10}\ne0&N_{10}=0\\ \hline
 P_0 & g_5=g_1+h_3 & h_5=-h_1+h_3\\
 P_1 & g_5=g_3-h_1 & -h_5=-h_1+h_3 .
\end{array}                                                     \tag{B.10}
\]
For example at $P_0$, $N_{10}=C_1 A_3$. If $C_1=0$, $N_{00}=A_1 A_3$ has slope $-h_1+h_3$.

\ttt{If $r_2=8$, only (B.9) occurs.} If $x$ were nonconstant on the projective component, it would attain both projectors. Since $r_2=8$, $X$ never vanishes. At either projector $N$ has column factor $F_6 e_s$ with both entries units. Its only possible support in the plane is column 0. The difference of the two prescribed slopes in that column would have to equal the difference for both columns of $F_6$. These differ by $4b_6\ne0$. Likewise $y$ is constant using $F_3$. Varying $m$ now forces $B_1=B_3=0$.

\subsection{Reducing the cyclic cases}\label{app:B9}
Suppose all six tests fail. Three consecutive eights are excluded by Proposition~A.1, so we can start at a centre of dimension six. The boundary case in Appendix~B.6 and the plane case in Appendix~B.7 each force three centres of one parity to have dimension six. Call that parity odd and let $k$ count the even centres of dimension six. We consider $k=2,0,1$ here and reserve $k=3$ for Appendix~B.11.

\ttt{Case $k=2$.} A cyclic shift puts the unique eight at $r_1$, possibly interchanging the parity labels. The other five equalities force a common nonzero $|b_j|$ and leave only $d_1$ free. Since $r_1=8$, $d_1$ must be nonzero. At centre~2 this same rank excludes an exceptional plane. But the left side of (B.6) or its positive-sign counterpart then has nonzero imaginary part while the right side is real.

\ttt{Cases $k=0,1$.} For $k=1$ we label the lone even six by $r_2$. In both cases $r_4=r_6=8$ rules out a boundary obstruction at centre~2. The odd parity must therefore have sign product $-1$, allowing the normalization in Appendix~B.7.

For $k=0$ every even test must fail on a plane. Equation (B.9) and its two cyclic shifts give $h_1=h_3=h_5=0$ and $D_1+D_3+D_5=0$. Taking the common zero of the two low cells in each odd $T_i$ makes all three matrices diagonal, with the three slopes in each diagonal position summing to zero. These zeros are real rotations because the half-angle tangents within each pair have equal magnitude. Two remaining angles can vary freely and the third closes the diagonal product, contradicting finiteness.

For $k=1$, $D_3=d_2=0$. At centre 5 the opposite parity cannot give a plane. Both options in (B.6), shifted cyclically, imply $D_5=D_1$. At centre 2, (B.8) and (B.9) both give $D_5=-D_1$. Thus all offsets vanish. The signs of the $b$'s can be chosen so that
\[
             b_6=b_1=b_2=b_3,\qquad b_4=b_5 .
\]
The odd equalities are already normalized. Reversing axes 1, 3 and 5 independently changes the corresponding pairs of signs while preserving the odd low-cell pattern. We claim that the failures at 4 and 6 now force
\[
                      h_5=0,\qquad g_1=g_3.                     \tag{B.11}
\]

If both failures come from planes, two shifts of (B.9) give $h_1=h_3$ and $h_5=0$. For $h_3\ne0$ the lower triangular $T_3$ has nonzero $10$ entry, so at centre~4 the first column of (B.10) at $P_0$ gives $g_1=g_3+h_5$, as required. For $h_3=0$ all three pairs fold as in the case $k=0$, which already contradicts finiteness.

\subsection{Completing the case of four sixes}\label{app:B10}
It remains to derive (B.11) when a boundary obstruction occurs. At centre~4 it can arise only at joint~3 because $r_6=8$. By conjugation we may put that end at $P_0$. The eliminated middle joint 1 uses $P_1$, and $(T_2)_{10}=0$. As $m$ varies, the rows of $P_0 F_3D(m)F_4D(y)$ form one ruling of a smooth quadric in $\PP^3$, since the four coefficients are independent by $r_4=8$. The fixed line of (B.4) meets generic members. It lies on the quadric by infinitely many intersections and belongs to the other ruling. Consequently $y$ is fixed at an interior value, since a coordinate value would confine the entire line to one coordinate, contrary to (B.4).

Multiplying the row equality on the right by $F_5$ cancels its adjugate. In each column $j$, both
$(F_3)_{0i}(T_5(y))_{ij}$ for $i=0,1$ must be proportional over $\CC$ to
$(F_6)_{1-j,1}(T_2)_{11}$. If both off-diagonal cells of $T_5$ are nonzero, their slopes give
\[
 f_3-b_3+g_5=f_6+b_6+h_2,\qquad
 f_3+b_3+g_5=f_6-b_6+h_2.
\]
Subtraction would give $b_3=-b_6$, contrary to the sign choice. It follows that $T_5$ is triangular, with opposite slopes $\pm h_5$ on its unit diagonal. Using $b_3=b_6$ in the two diagonal comparisons yields $h_5=0$ and $f_3=f_6+h_2$, exactly (B.11). For a boundary at centre~6 we can reflect the calculation. With zero offsets, reversing the links replaces $\alpha,a$ by $-\alpha,-a$, preserving $b,f$. The reflection exchanges $1,3$ and fixes $2,5$, so (B.11) holds in either case.

At centre~2 the endpoint conditions (B.10) now have a geometric consequence. A zero $10$ entry at either endpoint implies $h_1=h_3$. Otherwise $g_5=g_1+h_3=g_3-h_1$, giving $h_1=-h_3$. Combined with (B.11) these alternatives read
\[
    (f_6,f_1)=(f_2,f_3)\quad\text{or}\quad(f_6,f_1)=(f_3,f_2).
\]
Equal $b$ and $f$ values allow identical DH links by choosing twists in $(0,\pi)$ and signed lengths. For a half-turn $J$ about $z$, each zero-offset link satisfies $FJF=J$ projectively. Since $F_4=F_5$, a half-turn at joint~5 collapses that pair and leaves joints 4 and 6 to supply one rotation with a free split. The remaining links occur in order $ABAB$ or $ABBA$. In the first order $(ABJ)^2$ is scalar because $AB$ is a rotation and translation along $x$ and $J$ inverts it. In the second order $ABJBAJ$ is scalar. Either closure permits infinitely many choices of the split, contradicting finiteness.

\clearpage
\subsection{All six dimensions equal six}\label{app:B11}
In the remaining case $k=3$ every $d_j$ vanishes and all $|b_j|$ have the same nonzero value. Since the two parity sign products agree, we can normalize every sign to their common product.

At an actual solution neither triple can have both low entries zero. Otherwise its outer joints could vary with fixed product or ratio, producing a curve. The full cells determine $v$ and their relative scale, and a nonzero low cell recovers the outer ratios. This gives a regular local inverse to the map of Appendix~B.3 at each actual solution.

It follows that the two six-spaces in the common displacement frame must span eight dimensions. A smaller span would give a projective intersection of dimension at least four, where Study and one further quadric from each side could not isolate a point by the local dimension theorem. Even for an eight-dimensional span the same contradiction arises if Study vanishes on the common $\PP^3$.

\ttt{Positive sign product.} There are no exceptional planes by Appendix~B.7. From Appendix~B.6 every centre must satisfy $g_i=-h_{i+2}+h_{i-2}$. Adding the equations for $i$ and $i+2$ gives $f_i+f_{i+1}=0$. Hence $b_i$ alternate in sign and all cosines are equal. We may choose alternating twists $\alpha,-\alpha$ and equal lengths $a\ne0$. In the $X=P+\ee H$ frame of Appendix~B.3 both $H$ and the dual part of $F_6 X F_3$ must have zero diagonal. Writing $R$ for the primal rotation of $F_3$, the latter dual part is
\[
 R^{-1}\big[H+a(E_xP+PE_x)/2\big]R.
\]
Expand in $I,E_x,E_y=E_zE_x,E_z$. The first condition leaves only $x,y$ components in $H$. Trace of the second eliminates the $x$ component of $P$. Its $z$ component eliminates the $y$ component of $H$ because $\sin\alpha\ne0$. Thus Study vanishes on the common space, a contradiction.

\ttt{Negative sign product.} Choose all $b_i$ equal. Let $S_j$ mean that the sum of $f_j,f_{j+1},f_{j+2}$ equals half the total, so $S_{j+3}=S_j$. By (B.6) a boundary at $i$ requires $S_{i-1}$ or $S_{i-2}$. If two distinct conditions hold, rotate indices to $S_1,S_2$. Then $f_1=f_4$ and $g_3=g_6$. In the split centred at 3 and 6 the bridging links satisfy $F_1=F_4$. The low off-diagonal slope conditions share their difference, since $F_1 X F_1$ preserves the antisymmetric part up to a constant factor ($F_1$ is symmetric). Adjugation only reverses its sign. More explicitly, writing $X=P+\ee H$, the condition $2(H_{01}-H_{10})=g_3(P_{01}-P_{10})$ is then common to the two pairs of linear constraints. Hence the span has dimension at most seven.

If at most one condition holds, choose centre~2 with both boundary conditions false. These are exactly the two nonzero-entry options in (B.10), leaving $h_5=0$ and $h_1=h_3$. Equation (B.8) now gives $g_1=g_3$, or (B.9) gives $h_1=h_3=0$. Either outcome returns us to a folding contradiction, in Appendix~B.10 or B.9 respectively. \hfill$\square$

\clearpage
\subsection{An exact example with six equal dimensions}\label{app:B12}
For identity target and base, let $t_j=j$ for $j=1,\ldots,6$ and set
\[
 \tan(\alpha_j/2)=t_j,\qquad
 a_j=\frac{2t_j}{1+t_j^2},\qquad d_j=0.
\]
Since $b_j=1$, every coupling has dimension six. Exact tensor interpolation of the fourteen functions in Appendix~B.3 with the full left null spaces produces a $32$ by $12$ matrix at each centre. All six matrices have rank 12 at $(\cos q,\sin q)=(3/5,4/5)$. Each joint of a true solution must therefore lie in a finite set of zeros of a nonzero maximal minor. This verifies finiteness directly for the example.

To establish nonemptiness we choose an affine chart on the intersection of the two six-spaces and impose the two wedge relations in (B.2) together with Study. Lexicographic elimination gives a quartic factor $p(t)$ of the form
\[
 A(t^4+1)+B(t^3+t)-Ct^2
\]
with coefficients
\[
\begin{aligned}
 A&=8696489110008288308720000,\\
 B&=10445936375031769219655780,\\
 C&=75137969424284053845715449.
\end{aligned}
\]
Reconstructing all six nonzero joint ratios in the quotient by this polynomial gives a full dual-quaternion product that is a nonzero scalar matrix with zero dual part. This supplies a complex configuration directly. Counting the real configurations would require a further step.

The calculation is implemented in \texttt{UFCA\_six\_check.py} (SymPy~1.14, Python optimization disabled). For comparison, the alternating control $t=(2,-2,2,-2,2,-2)$ makes Study vanish on the common space and gives six ranks of 8 at the same test angle. A separate signed calculation checks (B.5) and the linear identities used in the cyclic argument.

\clearpage
\section{Loops containing a triple of dimension four}\label{app:C}
\subsection{Spherical and parallel triples}\label{app:C1}
A triple of dimension four has a particularly simple image. Its three axes either pass through a common point or are parallel, and the projective closure of the displacements is a linear three-space. We can therefore start with linear equations for the eliminated triple. The difficulty is to decide which solutions of those equations can be realized by joint rotations.

\ttt{Proposition C.1.} If the full complex solution set is finite and nonempty and at least one three-joint coupling dimension is four, some centre succeeds.

Together with Proposition~B.1 this covers the coupling dimensions allowed by finite, nonempty closure. The argument concerns the unprojected matrix in \eqref{eq:gamma} and permits multiple roots. Nonemptiness enters when we use an actual solution to rule out a positive-dimensional family. Appendix~C.10 shows what can happen without it.

Each digit in the table is the coupling dimension at one centre, read in cyclic order. Rotation and reflection reduce the list of patterns. Where the choice of end matters, we treat both ends or invoke the symmetric projective criterion, so the reduction requires no invariance of the multiplier under reflection.
\[
\begin{array}{c|c|l}
 &\text{Representative}&\text{Reason}\\\hline
 A&488688&\text{one of the two outer centres has dimension eight}\\
 B&486688&\text{same exclusion}\\
 C&486868&\text{two further tests, Appendices~C.7--C.9}\\
 D&486668&\text{two further tests, Appendices~C.7--C.9}\\
 E&484868&\text{two special triples, Appendix~C.6}\\
 F&488488&\text{opposite special triples, Appendix~C.2}\\
 G&484848&\text{two or three special triples, Appendix~C.6}
\end{array}
\]
These seven patterns remain after excluding adjacent $44,46,64$ and runs of $888$. Proposition~A.1 already covers such runs, which the argument below can also handle directly.

\subsection{Conventions and isolation}\label{app:C2}
We keep the spin coordinates of Appendices~B.2--B.4. For a unit $u=u_0+\varepsilon u_1$ over $\DD=\CC[\varepsilon]/(\varepsilon^2)$ the slope $\lambda(u)=2u_1/u_0$ adds in products. With $E_x$ having off-diagonal entries $-\ii$ and zero diagonal, and $E_z=\diag(-\ii,\ii)$, the factors are
\[
  F_j=\left(I+\tfrac{\ee}{2}(a_j E_x+d_j E_z)\right)
       \left(\cos\tfrac{\alpha_j}{2}I+\sin\tfrac{\alpha_j}{2}E_x\right),
 \qquad T_i(z)=F_{i-1}D(z)F_i .
\]
Here $D(z)=\diag(z_0,z_1)$, with joint ratio $z_1/z_0$ and endpoints given by the two coordinate projectors. Recall that $r_i$ is the sum of the four cell dimensions of $T_i$ over $\CC$ and that a two-dimensional cell never vanishes in $\DD$. As before, local DH frames, joint zeros and individual axis orientations may be chosen freely.

Isolation rules out coincident neighbours and four successive concurrent or parallel axes (Appendix~A.3). The cell calculation of Appendix~B.2 then leaves two ways to obtain $r_i=4$.
\begin{itemize}\setlength{\itemsep}{1pt}
\item[$\bullet$] \ttt{Spherical (S).} The three axes concur. Both links are nonparallel, and $a_{i-1}=a_i=d_i=0$.
\item[$\bullet$] \ttt{Parallel (P).} Orient the three axes alike. The two twists are zero and both transverse link lengths are nonzero.
\end{itemize}
Since a six requires two skew links with equal absolute Bennett ratios, and adjacent fours would violate isolation, both neighbours of a four must be eights. Label a chosen four by centre~5.

Could the opposite centre also have dimension four? Relative to a common solution, each triple moves in the group fixing a point or in a planar displacement group. Express both groups in the same space frame with the solution translated to the identity. Their intersection always contains a nonconstant one-parameter subgroup. Two spherical groups admit rotations about the line of centres, a spherical and a planar group admit rotations about a normal through the fixed point, and two planar groups admit translations in a common direction. Over $\CC$ a nonzero infinitesimal rotation also handles an isotropic line.

Matching both triples to the subgroup imposes at most six local equations on the six joints and one subgroup parameter. The local dimension theorem gives a positive-dimensional germ through the solution. Choosing a parameter with nonzero derivative at the identity lets us recover it from either motion, so the germ must vary in the joints themselves. Finiteness therefore leaves $r_2=6$ or $8$.

\subsection{Elimination by four linear conditions}\label{app:C3}
For generic middle variable $m$ at centre 2 write
\[
 K=T_2(m),\quad X=D(x)K D(y),\quad N=F_6 X F_3=T_1(x)D(m)T_3(y).
\]
Closure requires $[N]=[\ad(D(u)T_5(v)D(w))]$, where $(u,v,w)$ are the eliminated joints. The right-hand side spans a projective three-space $L$. In case S each entry of $N$ lies on a unit line of slope $\ii\sigma_j d_4$ for column $j$, with $\sigma_0=1,\sigma_1=-1$. In case P the off-diagonal primal entries vanish and the diagonal slopes are $\ii\sigma_j(d_4+d_5)$. We interpret each slope condition as the linear equation $2u_1=\lambda u_0$, valid also at zero. Either description gives four linear forms $\ell_j$, one per cell.

The ordinary image is dense in $L$ for different geometric reasons in the two cases. In S the middle turn varies the dot product of the end directions, and the outer turns complete a generic orientation. In P the two-link endpoint has generically nonsingular planar Jacobian and the last angle sets the orientation.

For generic $m$ the full fallback has rank 12 exactly when the retained surface misses $L$. In one direction, density and the homogeneous row identification in Appendix~B.3 turn any intersection into a monomial evaluation vector in the kernel.

For the converse, consider $\Phi(\xi)=F_6(K_{ij}\xi_{ij})_{ij}F_3$. The two links are not both parallel, so the entries of $K$ are generically units. In particular the image contains no nonzero purely dual matrix. The inverse image $V_j$ of matrices supported on cell $j$ alone has dimension at most one and contains no rank-one array. Interior parameters would give an invertible matrix. At the boundary, one row or column factor has both entries nonzero and the other contains a unit.

Products of $\ell_j$ with any coordinate in a different cell are UFCA row combinations by the two weight-zero spaces in Appendix~B.3. Regard the pulled-back $\ell_j$ as coefficient columns. A kernel vector $w_{ab}$ gives symmetric matrices
\[
           (H_s)_{ij,kl}=w_{s+i+k,j+l},\qquad s,i,j,k,l\in\{0,1\}.
\]
By the product equations, $H_0\ell_j,H_1\ell_j$ belong to $V_j$. The two-row argument of Appendix~B.4 applies because, after reshaping, the second row of the first equals the first row of the second. Both arrays vanish. Symmetry now places $H_0v,H_1v$ in $W=\Phi^{-1}(L_{\rm vec})$ for every $v$. If the surface misses $L$, this space has no nonzero rank-one array. Its dimension is at most one, since a pencil of two independent arrays would have a singular member over $\CC$ by the binary determinant. Repeating the two-row argument gives $H_0=H_1=0$, whose entries include every $w_{ab}$.

\subsection{What persistent failure forces}\label{app:C4}
First consider what a retained endpoint would imply in case S. At $x=P_s$ the two components of $F_6 e_s$ must lie on lines of the same slope, since the other factor has a unit component. A parallel link would contribute a forbidden nonzero pure dual. For a nonparallel link write $b_j=a_j/\sin\alpha_j$. Vanishing of the slope difference $-2\ii d_6-2\sigma_s b_6$ would place axis~1 through the spherical centre, making four axes concurrent. At $y=P_t$ the prescribed column slopes similarly force $b_3=d_4=0$. In P both bridging links are nonparallel because four parallel axes are excluded. Their entries are units, so the rank-one primal matrix at an endpoint cannot be diagonal. The retained parameters must be interior in either case.

Suppose now that centre~2 fails identically. The four linear conditions on $\xi$ define a matrix $M(m)$ with $W=\ker M(m)$ as in Appendix~C.3. Failure gives generic rank at most three. To obtain a unique reduced configuration we need the opposite inequality.

At an actual solution the retained variables must be isolated in the reduced system $[N]\in L$. Locally the primal determinant is nonzero, so the invertible part of $L$ describes the spherical or planar displacement coset. A curve of reduced solutions, together with the three eliminated variables, would have local dimension at least four. Matching motions within the smooth three-dimensional coset would impose only three equations, leaving a curve of actual solutions.

The equations on $\xi=xy^\mathsf{T}$ remain valid near such a solution even if $K$ has a special zero, since $N$ is invertible there. If the generic rank were at most two, an actual point of rank two would require locally only two equations in three variables. At rank at most one a curve remains on the fixed-$m$ quadric. Both conclusions are local at a torus point, so restricting to the open torus preserves the contradiction to isolation.

The generic rank is therefore three. For a generic real middle angle there is exactly one projective rank-one array solving the reduced equations. Complex conjugation of angles acts on joint ratios by $z\mapsto1/\bar z$ and preserves these equations. Uniqueness forces $x,y$ to represent real angles as well. We may now exclude the finitely many middle angles of actual solutions.

In S every real reduced orientation with noncollinear end directions lifts over $\CC$. An affine cosine with nonzero coefficient realizes the required dot product, and the nonzero transverse squared length lets the outer rotations complete the match. In P the two-link cosine law and orientation matching lift every nonzero real transverse displacement. Zero displacement also lifts for $|a_4|=|a_5|$. Persistent failure therefore requires a diagonal $N$ and unequal lengths in P, or a diagonal or anti-diagonal $N$ in S. We restrict to a real interval with fixed support.

\subsection{Specialization and alignment}\label{app:C5}
Since the two supported cells have fixed slopes, the matrices of Appendix~C.4 lie on a projective line in $L$. The closure of a component dominating $m$ in $(\PP^1)^3$ reaches both projectors $m=P_j$. At each, every path entry of $F_1 P_j F_2$ is nonzero in $\DD$ because the links are not both parallel. The retained product remains nonzero for all $x,y$, so
\[
                 N=T_1(x)P_j T_3(y)
\]
has nonzero primal part by the line description but singular primal determinant. Exactly one cell survives, and it is a unit. Both the column and the row factors must therefore have a zero entry in $\DD$, forcing $r_1,r_3<8$. This disposes of patterns A and B. The two neighbours of the four satisfy $r_4=r_6=8$.

We call a value of a triple \emph{aligned} when $T_i$ is diagonal or anti-diagonal over $\DD$. The two outside axes then coincide as lines, with their relative sign recorded by the support. When $r_2=8$, the retained parametrization is a Segre embedding. Its image along the component fills the line because $m$ varies and the embedding is injective. The degree of that line is the sum of the three projection degrees. Since $m$ already contributes one, $x$ and $y$ are constant. Specialization at both ends of $m$ shows that the constant invertible matrices $T_1,T_3$ are aligned.

For a spherical triple we can also establish alignment when $r_2=6$. With the origin on axis~2 denote the two copies of the spherical centre by $A(x),B(y)$. The position equation reads $R_2(m)A(x)=B(y)$. Each centre traces a circle of nonzero radius, since a zero radius would place the corresponding joint axis through the centre. Under $P\mapsto (k_2\cdot P,P\cdot P)$ each circle maps affinely in its cosine and sine coordinates to a point, line or irreducible conic over $\CC$.

At an actual solution the centre lies off axis~2 by isolation. Locally, equality of the two images then determines $m$ uniquely. One nonzero transverse circular coordinate gives its ratio and equality of products determines the other coordinate. A constant image would leave its circle parameter free. If the image closures coincided, both maps would factor through the same smooth line or conic, reducing equality to one local equation in $x,y$. Either possibility would leave a curve.

The images consequently meet in finitely many points with finite preimages. Along the real interval of Appendix~C.4 the pair $x,y$ must be fixed, placing the common point on axis~2. Collinearity of the end directions throughout the interval then forces both end axes to coincide with axis~2, giving alignment of $T_1,T_3$ here as well.

\subsection{Two or more dimension-four centres}\label{app:C6}
From now on suppose all six tests fail. Number any chosen four as centre 5. Opposite fours are impossible, and the other possible fours are at 1 and 3. If either occurs, $r_2=8$. The transfer matrices at 1 and 3 must therefore align by Appendix~C.5.

A parallel triple at centre~5 would require $|a_4|\ne|a_5|$ by Appendix~C.4. Applying the alignment argument at a second four would force the outside axes of $T_5$ to coincide, which is possible only for equal absolute transverse lengths. It remains to consider spherical fours.

Suppose $r_1=r_5=4$, so centre~3 is either six or spherical and all three odd transfers admit alignment. A spherical transfer here can attain only the sign opposite to the one required when eliminating it. To see why, failure at that elimination gives a real alignment of the other two transfers. The required support and axial translation already agree with its span by Appendix~C.4. If the support were attainable, the two outer turns could match any residual rotation about the common axis, lifting the entire reduced interval and contradicting finiteness.

At a six, only one sign of alignment is possible because the two full cells cannot vanish. Reverse the orientations of the even axes as needed so that the alignments of $T_1,T_3$ are diagonal. The alignment of $T_5$ must then be anti-diagonal. Put
\[
                  D_1=d_6,\qquad D_3=d_2,\qquad D_5=d_4 .
\]
At an aligned spherical transfer the slope of its nonzero row-$0$ entry is $-\ii D_i$ and that in row 1 is $\ii D_i$. The same is true for an aligned diagonal six by (B.5), since its two low cells vanish together.

Write the cyclic closure product as $T_1D(z_2)T_3D(z_4)T_5D(z_6)$. Eliminating $T_5$ on the failed interval requires diagonal support in the linear span, so $D_1+D_3+D_5=0$. Eliminating $T_1$ instead requires anti-diagonal support because the other two signs differ. The path from row 0 uses row 1 of each remaining transfer, giving $-D_1+D_3+D_5=0$. Together the equations force $d_6=0$. Links 5 and 6 then have zero transverse lengths and meet at the same point on axis~6, making four successive axes concurrent. This excludes E and G.

\subsection{The final patterns C and D}\label{app:C7}
Only $r_1=r_3=6$, $r_5=4$, $r_4=r_6=8$ remain. Here $r_2$ is eight or six. Links 6, 1, 2, 3 are skew, $d_1=d_3=0$. With signs chosen to put the low cells at $01,10$ for both sixes, write $f_j=b_j\cos\alpha_j$ and $h_i=f_{i-1}-f_i$, $g_i=f_{i-1}+f_i$ at those centres. In S choose the signs by making the forced alignments diagonal. Then
\[
            h_1=h_3=0,\qquad D_1+D_3+D_5=0.                    \tag{C.1}
\]
For P we only need the low-cell pattern. In either case if $r_2=6$, arrange $b_6=b_1=b_2=b_3$ by reversing axes 1 and 3 as needed. In this case $D_3=0$.

Consider centre~4, retaining $(3,4,5)$ and eliminating the six at centre~1. The local arguments in Appendices~B.4--B.5 need only the dimensions of the two triples, distinct neighbours and the exclusion of four consecutive parallel or concurrent axes. A boundary obstruction would lower a flanking dimension below eight. Here it must be six, since the flanking centres are 2 and 6.

With $r_6=8$ a boundary obstruction requires $r_2=6$ and a projector at joint~3. Conjugation lets us choose $P_0$. The eliminated middle projector at joint~1 is then $P_1$ and $(T_2)_{10}=0$. Since $r_4=8$, the rows of $P_0F_3 D(m) F_4 D(y)$ trace a smooth quadric in the projective row space. Fixing $m$ gives one ruling. By (B.4) the fixed line on the eliminated side meets a generic member, so it lies on the quadric in the other ruling. This fixes $y$ at an interior value, as an endpoint would give single-coordinate support to the entire line.

Multiplication on the right by $F_5$ places both entries indexed by $i=0,1$ on the same unit line for each $j$,
\[
       (F_3)_{0i}(T_5(y))_{ij}
        \ \in\ \CC\,(F_6)_{1-j,1}(T_2)_{11}.                  \tag{C.2}
\]
This follows by separating the coefficients of $m_0,m_1$ after the multiplication cancels the final adjugate of $F_5$ and leaves the adjugate of $F_6$ on the eliminated side.

\subsection{Boundary and plane exclusions}\label{app:C8}
In P equation (C.2) forces both pure dual off-diagonal entries of $T_5$ to vanish. This contradicts unequal lengths. In S a column containing two nonzero entries of $T_5$ would require their products with the two coefficients of the first row of $F_3$ to have the same slope. The real parts differ by $2b_3\ne0$. Thus $T_5$ must be monomial. A diagonal support lifts the reduced interval of Appendix~C.4, which is impossible. For anti-diagonal support the difference between the real parts for columns $1$ and $0$ in (C.2) is $-2b_3$ on the left and $2b_6$ on the right, impossible since $b_3=b_6\ne0$.

Reflection gives the boundary exclusion at centre~6. Reversing the loop and inverting the factors sends $\alpha,a$ to $-\alpha,-a$ and preserves $b,f$. The axial translation moves to the next reversed link with opposite sign. The real-part comparisons therefore hold with centres 1 and 3 interchanged. Here reflection acts on the projective intersection of Appendix~B.4.

For the interior case at centre~4, let $x,m,y$ denote joints $3,4,5$. Finiteness forces a persistent intersection to come from an invertible point on the eliminated six with no joint lift. Applying the plane description in Appendix~B.7 and conjugating if necessary gives
\[
    N=T_3(x)D(m)T_5(y),\qquad N_{01}=0 .
\]
The $00,11,10$ cells belong to unit lines with respective slopes
\[
                h_1+\ii D_1,\quad -h_1-\ii D_1,\quad g_1+\ii D_1.       \tag{C.3}
\]
On a dominating projective component, $r_4=8$ precludes base points. If $x$ varied, it would reach both projectors, providing column factors $F_2 e_s$ with two unit entries. Only column 0 of $N$ could survive, so the difference of its prescribed slopes would have to agree with the difference for each $s$. The latter two differences are separated by $4b_2\ne0$, forcing $x$ to be constant.

In the parallel case $y$ must also be constant. At a projector the row factor of $F_5$ would have a nonzero pure dual entry, incompatible with the plane and a nonzero primal part. Separating the two coefficients of $m$ in $N_{01}$ gives $(T_5)_{01}=(T_3)_{01}=0$, since the full $00$ cell of $T_3$ never vanishes and the diagonal of $T_5$ consists of units. In $N_{10}$ the coefficient of $m_1$ is $(T_3)_{11}(T_5)_{10}$. Its first factor is a unit and the product is purely dual, so (C.3) forces it to vanish. Both off-diagonal entries of $T_5$ would vanish, contradicting unequal lengths.

\subsection{The last spherical case}\label{app:C9}
Write $A_j,B_j,C_j,E_j$ for cells $00,01,10,11$ of $T_j$. For the centre-4 plane of Appendix~C.8 we have
\[
          m_0 A_3 B_5 +m_1 B_3 E_5=0,\qquad
          N_{00} E_5=m_0 A_3\det T_5 .
\]
The entry $E_5$ is a unit. Otherwise $E_5=0$ since $T_5$ is spherical, and $A_3 B_5\ne0$. Also $N_{00}$ is a unit by invertibility in the plane. As $E_5$ has slope $\ii D_5$, equations (C.1) and (C.3) give
\[
                     \lambda(A_3)=\ii D_1+\ii D_5=-\ii D_3 .
\]
A full cell is an invertible linear function of the two homogeneous joint coordinates, so a prescribed slope determines the parameter uniquely. This is precisely the aligned value of $T_3$ in Appendix~C.5. Thus $B_3=C_3=0$, $B_5=0$, and $C_5\ne0$, since the required diagonal support of $T_5$ is unattainable. Now $N_{10}=m_1 E_3 C_5$ gives
\[
                 g_1+\ii D_1=\ii D_3+\ii D_5=-\ii D_1 .
\]
Both parameters are real, so comparison of real and imaginary parts gives $g_1=D_1=0$.

At centre~6 the remaining possibility is a plane for $N'=T_5D(m)T_1$ with $N'_{01}=0$ and (C.3) indexed by 3. Here $A_5$ is a unit, since otherwise $B_5E_1\ne0$. From $N'_{11} A_5=m_1 E_1\det T_5$ we obtain $\lambda(E_1)=-\ii D_3-\ii D_5=\ii D_1$, forcing alignment of $T_1$. Again $B_5=0$, $C_5\ne0$, so the $10$ entry yields $g_3+\ii D_3=\ii D_5-\ii D_1$. It follows that $g_3=D_5=0$ and all three offsets vanish.

We can now return to the two circles in Appendix~C.5. Since $g_1=g_3=h_1=h_3=0$, all four skew links have right-angle twists after choosing signs. Their lengths in order $6,1,2,3$ are $a,a,b,b$ with $ab\ne0$. In the axis-2 frame both circles lie in the $xz$ plane before rotation. Their $(X,Z)$ coordinates are $(-a(1+\cos q_1),-a\sin q_1)$ and $(b(1+\cos q_3),b\sin q_3)$. Off axis, the rotation about axis 2 must have sine zero, cosine $\eta=\pm1$. The two equations then are
\[
       X^2+Z^2+2\eta aX=0,\qquad X^2+Z^2-2bX=0 .
\]
Subtracting gives $2(\eta a+b)X=0$. A zero coefficient makes the circles coincide. Otherwise $X=Z=0$ lies on the rotation axis. Both alternatives preclude the isolated reduced position required by Appendices~C.4--C.5, completing the argument for Proposition~C.1. \hfill$\square$

\clearpage
\subsection{Two finite examples and an empty complex fibre}\label{app:C10}
The following examples use standard DH links with identity target and base. For the spherical example C the parameters are
\[
 a=(1,2,2,0,0,1),\quad d=(0,1,0,-1,0,0),\quad
 \tan(\alpha/2)=(1,1,1,1,2,1)
\]
componentwise. Its coupling dimensions in the present numbering are $(6,8,6,8,4,8)$. In the notation of Appendix~C.9, the two circles for each $\eta=\pm1$ are
\[
 X^2+Z^2+2\eta X=0,\qquad X^2+Z^2-4X-2Z=0 .
\]
At the axial origin any $q_2$ satisfies the position equation, but the required direction cosine is 1. A middle wrist turn with cosine $-5/4$ would leave a fixed nonzero transverse component $3/5$ even over $\CC$, so no outer turn can align the directions. At the off-axis points $(-1/5,3/5)$ and $(1,-1)$ the required direction cosine is $3/5$, giving $\cos q_5=-3/4$. Each point admits two real configurations by exact forward substitution. These four exhaust the complex fibre.

At $(\cos q,\sin q)=(3/5,4/5)$ the six ranks $(10,11,12,10,10,12)$ attain their respective maxima. Only centres 3 and 6 succeed. For comparison, the parallel example P has $a=(2,1,1,3,4,2)$, the same offsets as C and $\tan(\alpha/2)=(1,1,1,0,0,1)$. Its coupling dimensions and count of four verified real solutions agree with C, while the maximal ranks are $(12,11,12,12,10,12)$.

The effect of nonemptiness is visible in a small change to C. Setting all offsets to zero gives $a=1,b=2$ for the two circles of Appendix~C.9. Their only common point is now the origin, whose required alignment still has no lift. The complex fibre is empty and all six choices fail, with maximal ranks $(8,10,8,10,8,10)$.

The script \texttt{UFCA\_four\_check.py} constructs both left null spaces. For a claimed upper bound $r<12$ it evaluates the matrix at $2(r+1)+1$ distinct rational circle points, one more than the degree bound for every $(r+1)$-minor of $z\Gamma$. The other pattern samples test the rank calculation alone and carry no assertion about finiteness or existence.

\end{document}